\documentclass{article}
\usepackage{iclr2027_conference,times}

\usepackage{url}
\usepackage{graphicx}
\usepackage{amsmath}
\usepackage{amssymb}
\usepackage{booktabs}
\usepackage{algorithm}
\usepackage{algorithmic}
\usepackage[hidelinks]{hyperref}

\iclrfinalcopy
\hypersetup{
  pdftitle={PACE: Phase-Dispersion-Aware Cache Scheduling for Accelerating Diffusion Models},
  pdfauthor={Zhongjing Du, Xuehan Hou, Lei Zhu, Xiao Chen, Yuxuan Chen, Zhihao Li, Hongbo Jin, Chang Liu, Jie Chen}
}

\title{PACE: Phase-Dispersion-Aware\\
Cache Scheduling for\\
Accelerating Diffusion Models}

\author{%
  \href{https://openreview.net/profile?id=~Zhongjing_Du1}{Zhongjing Du}\textsuperscript{1,2},
  \href{https://openreview.net/profile?id=~Xuehan_Hou1}{Xuehan Hou}\textsuperscript{1},
  \href{https://openreview.net/profile?id=~Lei_Zhu18}{Lei Zhu}\textsuperscript{1},
  \href{https://openreview.net/profile?id=~Xiao_Chen18}{Xiao Chen}\textsuperscript{4},
  \href{https://openreview.net/profile?id=~Yuxuan_Chen10}{Yuxuan Chen}\textsuperscript{1},\\
  \bfseries\href{https://openreview.net/profile?id=~Zhihao_Li27}{Zhihao Li}\textsuperscript{1,2},
  \href{https://openreview.net/profile?id=~Hongbo_Jin1}{Hongbo Jin}\textsuperscript{1},
  \href{https://openreview.net/profile?id=~Chang_Liu9}{Chang Liu}\textsuperscript{4,\textdagger},
  \href{https://openreview.net/profile?id=~Jie_Chen15}{Jie Chen}\textsuperscript{1,2,3,\textdagger}\\[3pt]
  {\normalfont\small \textsuperscript{1}\,School of Electronic and Computer Engineering, Peking University, Shenzhen, China}\\
  {\normalfont\small \textsuperscript{2}\,Pengcheng Laboratory, Shenzhen, China}\\
  {\normalfont\small \textsuperscript{3}\,AI for Science (AI4S)-Preferred Program, Peking University Shenzhen Graduate School, China}\\
  {\normalfont\small \textsuperscript{4}\,Tsinghua University}\\[3pt]
  {\normalfont\small \textsuperscript{\textdagger}\,Co-corresponding authors.\qquad
   Email (Zhongjing Du): \href{mailto:zjdu25@stu.pku.edu.cn}{\texttt{zjdu25@stu.pku.edu.cn}}}%
}

\begin{document}
\maketitle

\begin{abstract}
Feature caching accelerates Diffusion Transformers (DiTs) by reusing
or forecasting internal features across denoising steps, but the
placement of the few steps that are still fully computed, the cache
schedule, is usually set by fixed intervals or by generic feature
distances. Both criteria are blind to \emph{what} is changing in the
image and can skip the brief window in which global structure first
forms; the resulting errors are never repaired by later steps. We
identify this window spectrally: phase-swap and perturbation
analyses show that cache-induced structural corruption is carried by
the Fourier phase, not the amplitude, of the model's predicted clean
signal. Building on this, we propose PACE, a scheduler that
calibrates, once per backbone and without training, a
phase-dispersion profile measuring how fast the in-band spectral
coefficients bend along the trajectory, and places computation
anchors at equal quantiles of its cumulative mass. This equal-mass
rule is the minimax- and convex-cost-optimal partition of the
calibrated profile, is prompt-invariant after normalization, and
plugs into reuse- and prediction-based caches with an anchor lookup
and no runtime cost. Under identical numbers of function evaluations,
PACE improves fidelity to full sampling on FLUX.1-dev, SiT-XL/2,
Wan2.1-1.3B, and HunyuanVideo-13B; on video generation it raises
PSNR over the strongest baseline, SeaCache, by 6.5--13.6\,dB while
matching its latency, and it is the only schedule that recovers the
motion dynamics of full sampling.
\end{abstract}

\section{Introduction}

Diffusion Transformers (DiTs)~\citep{dit} power high-fidelity image
and video generation~\citep{flux,hunyuanvideo,du2026controlpose,zhu2026omnihuman,hou2026anchor,hou2026demochain}, but their
iterative denoising requires many sequential forward passes through a
large Transformer denoiser, hindering latency-sensitive deployment.
Existing acceleration methods either reduce the number of sampling
steps~\citep{dpmsolver,unipc,lcm,dmd} or lower the per-step
cost~\citep{qdiffusion,efficientattn,tokenreduction}. Feature caching
follows the latter direction: it exploits the temporal redundancy of
hidden states to replace selected full computations with reused or
forecasted features~\citep{deepcache,taylorseer}, and is training-free.

\begin{figure}[t]
\centering
\includegraphics[width=0.7\linewidth]{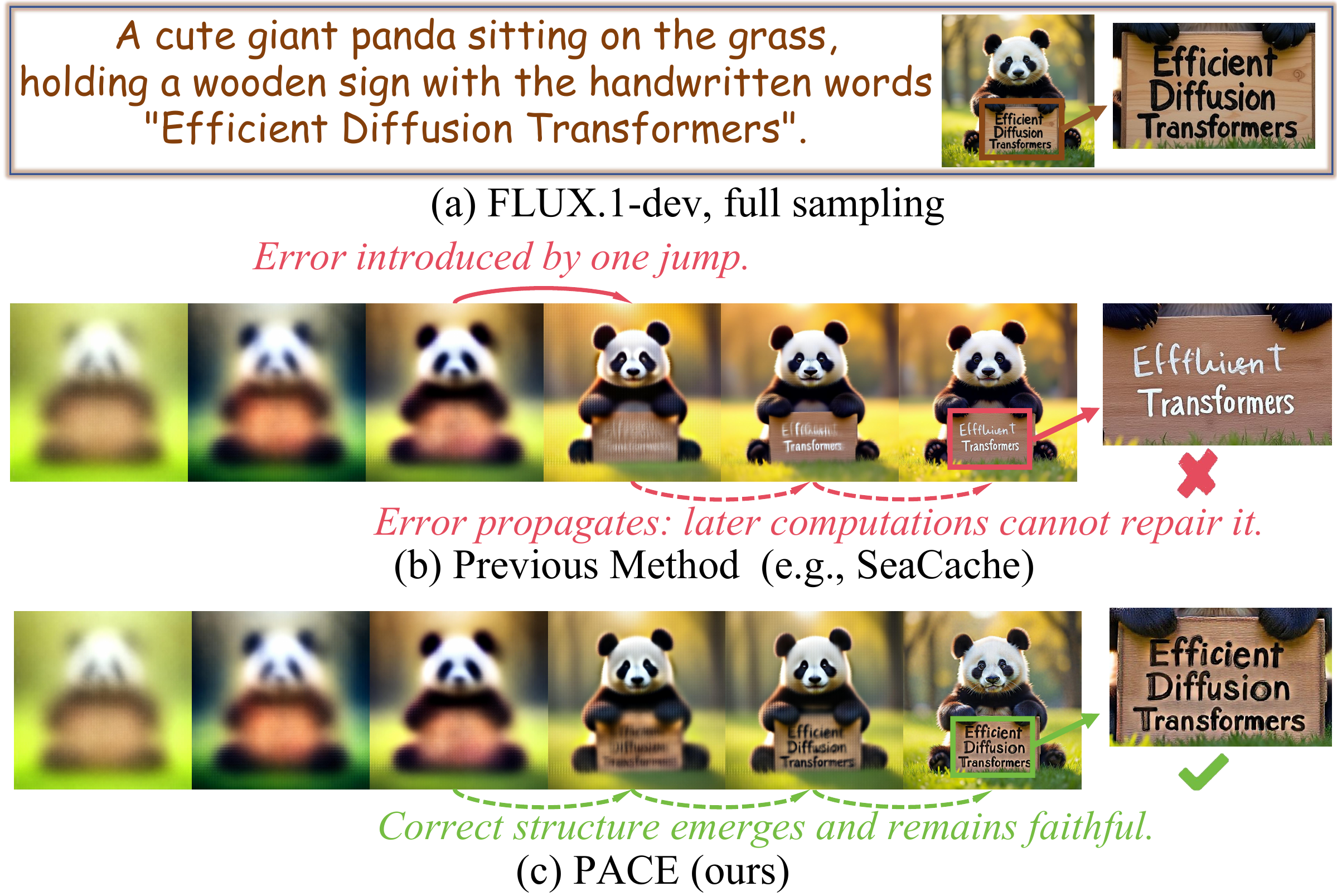}
\vspace{-10pt}
\caption{A motivating failure case. Both schedulers accelerate
50-step FLUX.1-dev with eight full computations
($\approx4\times$ speedup). (a) Full sampling forms the sign text
correctly. (b) SeaCache jumps across the early structure-formation
window; the text error introduced there (solid red) propagates
irreparably (dashed red). (c) PACE concentrates anchors on this
window and preserves the text (green).}
\label{fig:intro}
\end{figure}

\begin{figure}[t]
\begin{minipage}[t]{0.40\linewidth}
\centering
\includegraphics[width=\linewidth]{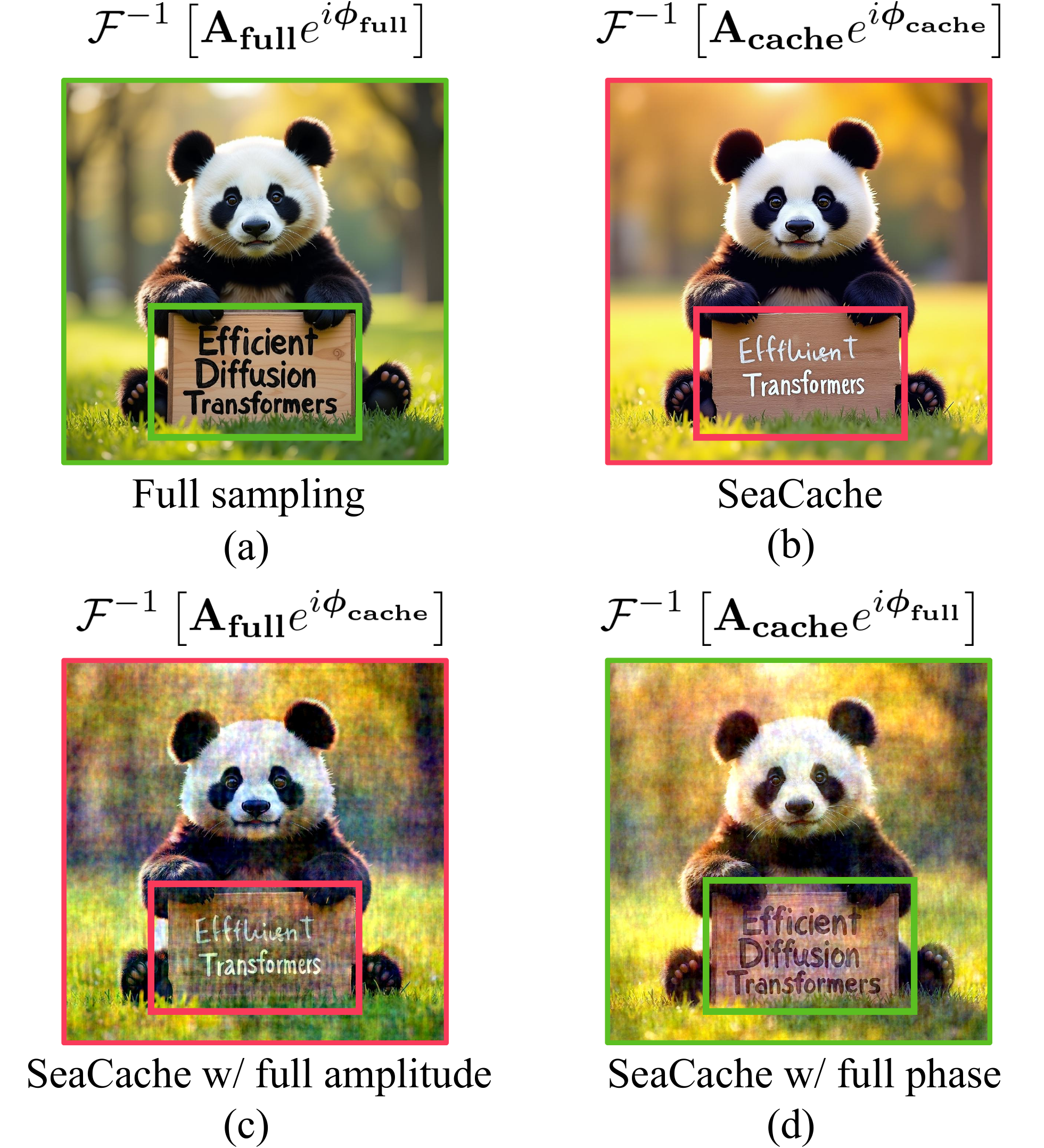}
\vspace{-8pt}
\caption{Phase-swap analysis on the motivating scene. Outputs of
(a) full sampling and (b) SeaCache are written as
$\mathcal{F}^{-1}[\mathbf{A}e^{i\boldsymbol{\phi}}]$.
(c) The amplitude of (a) with the phase of (b) leaves the text
corrupted; (d) the reverse swap restores it.}
\label{fig:phase_swap}
\end{minipage}\hfill
\begin{minipage}[t]{0.57\linewidth}
\centering
\includegraphics[width=\linewidth]{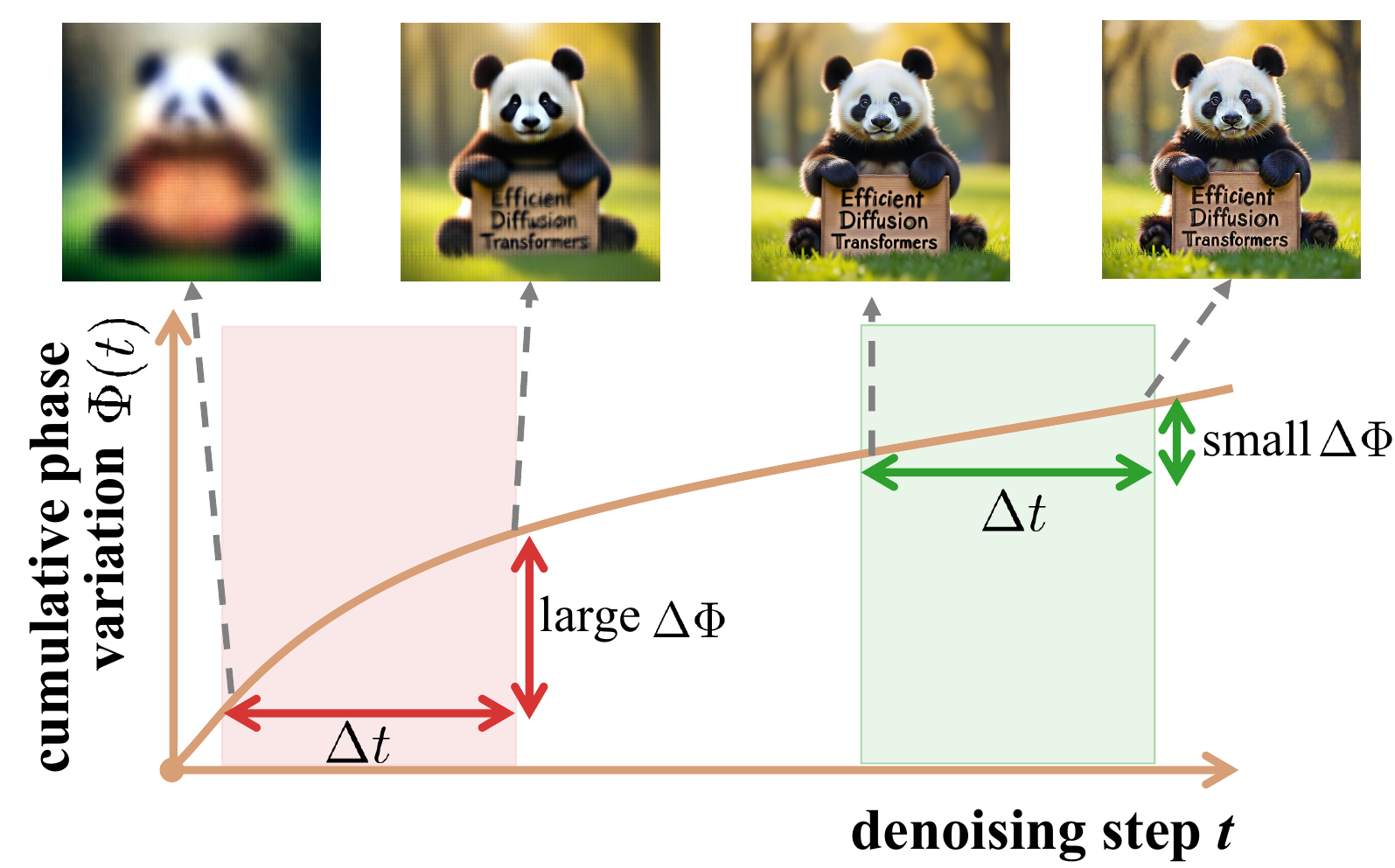}
\vspace{-8pt}
\caption{Cumulative phase variation $\Phi(t)$ of the predicted
clean signal along a full FLUX.1-dev trajectory. Structure emerges
where phase changes most rapidly, so equal-length cache intervals
$\Delta t$ carry unequal risk: the early one spans a large
$\Delta\Phi$ and causes the corruption of
Figure~\ref{fig:phase_swap}; the late one is nearly harmless.}
\label{fig:phase_growth}
\end{minipage}
\end{figure}

Despite this progress, deciding when to refresh the cache remains an
open problem. Existing schedulers either refresh at fixed
intervals~\citep{taylorseer,hicache}, ignoring the highly non-uniform
dynamics of the denoising trajectory, or allocate computation from
generic estimates of feature change, obtained online or searched
offline~\citep{foresight,dicache,seacache,dpcache,cem}. Both criteria
are agnostic to the structural content of the image and can overlook
the short window in which global structure first forms. As shown in
Figure~\ref{fig:intro}, one long cache jump of
SeaCache~\citep{seacache} skips the steps where the sign text first
becomes determined; the error introduced there propagates through
the remaining denoising steps, which cannot repair it. Under a fixed compute budget, the central
scheduling question is therefore not how much feature discrepancy can
be tolerated, but where full computation must be spent to preserve
emerging structure. To identify what carries the emerging image structure, we perform a phase-swap experiment (Figure~\ref{fig:phase_swap}): decomposing the generated images into Fourier amplitude and phase, swapping the correct phase into a corrupted output restores the sign text, whereas swapping the correct amplitude does not. Together with a first-order perturbation analysis, this indicates that structural corruption is primarily associated with Fourier phase rather than amplitude.

This observation yields a concrete scheduling criterion: a cache
interval is harmful precisely when the phase spectrum evolves rapidly
within it. As Figure~\ref{fig:phase_growth} shows, this variation
concentrates in a short structure-formation window, so full
computations should be metered by the per-step rate of
phase-sensitive spectral variation, which we term
\emph{phase dispersion}. We instantiate this criterion as
\textbf{PACE}, a \textbf{P}hase-Dispersion-\textbf{A}ware
\textbf{C}ache sch\textbf{E}duler operating under a fixed NFE
budget. PACE
consists of two offline stages. In the \emph{calibration} stage, it
estimates a phase-dispersion profile that measures the curvature of
complex spectral coefficients of predicted clean signals within a
fixed structure band; the normalized profile is empirically stable
across prompts and is therefore calibrated once per backbone. In the
\emph{scheduling} stage, it places computation anchors at equal
intervals of cumulative dispersion mass, which minimizes the total
proxy error under an explicit convex interval-cost model. The
resulting static schedule requires no training, per-prompt tuning, or
online gating. In summary, our main contributions are:
\begin{itemize}
\item \textbf{A phase-based perspective on cache scheduling.}
Through phase-swap experiments and perturbation analysis, we show that
cache-induced structural corruption is more directly associated with
Fourier phase. Under locally coherent extrapolation residuals, phase
errors can accumulate across reuse steps and persist after subsequent
refreshes (Appendix~\ref{app:phase_accumulation}).
\item \textbf{The PACE framework.} We propose a training-free,
plug-and-play cache scheduler that calibrates an empirically stable normalized
phase-dispersion profile offline and reallocates computation anchors toward
the structure-formation window, integrating with both reuse- and prediction-based caches with identical NFE and zero runtime overhead.
\item \textbf{Outstanding performance.} Across image generation
(FLUX.1-dev, SiT-XL/2) and video generation (Wan2.1-1.3B,
HunyuanVideo-13B), PACE consistently outperforms existing caching
methods under identical NFE budgets, surpassing the strongest
baseline SeaCache by 6.5--13.6\,dB PSNR on video generation at the
same latency.
\end{itemize}

\section{Related Work}
\subsection{Generative Model Acceleration}
Diffusion inference is accelerated along two main directions. The
first reduces the number of sampling steps: high-order solvers such as
DPM-Solver~\citep{dpmsolver} and UniPC~\citep{unipc} admit larger step
sizes, while
distillation methods such as LCM~\citep{lcm} and DMD~\citep{dmd}
compress the trajectory into a few steps at the cost of additional
training. The second lowers the per-step cost by quantizing the
denoiser~\citep{qdiffusion}, optimizing attention
kernels~\citep{efficientattn}, or pruning redundant
tokens~\citep{tokenreduction}, all of which modify the model or its
implementation. Feature caching also reduces per-step cost, but is
training-free and leaves the model, solver, and sampling procedure
untouched; PACE belongs to this family and is complementary to
step-reduction methods.

\subsection{Caching-based Acceleration}
Existing caching methods differ in what is reused and when reuse is
triggered.

\textbf{Reuse-based caches} exploit feature similarity at multiple
granularities: DeepCache~\citep{deepcache} at the block level of U-Net
backbones, FORA~\citep{fora} at the module level of DiTs, and
ToCa~\citep{toca}, ClusCa~\citep{clusca}, and
FastCache~\citep{fastcache} at the token level. For video generation,
PAB~\citep{pab}, ProfilingDiT~\citep{profilingdit}, and
FasterCache~\citep{fastercache} extend reuse to the temporal
dimension.

\textbf{Predictive caches} replace plain reuse with forecasting.
TaylorSeer~\citep{taylorseer} extrapolates the features of skipped steps
with a Taylor expansion of cached history, and HiCache~\citep{hicache}
stabilizes higher-order extrapolation with a Hermite polynomial basis. FoCa~\citep{foca} recasts caching as solving a feature ODE, and
AB-Cache~\citep{abcache} derives the extrapolation from Adams--Bashforth
integration.
CG-Taylor~\citep{cgtaylor} and SpeCa~\citep{speca} further gate or verify
the forecasts on the fly, SpecDiff~\citep{specdiff} refines token
selection with speculative future information, while
SVD-Cache~\citep{svdcache} forecasts the
principal feature subspace and reuses the residual.

\textbf{Adaptive schedulers} decide online when a refresh is necessary.
TeaCache~\citep{teacache} accumulates differences of timestep-modulated inputs against a threshold, AdaCache~\citep{adacache} adapts the schedule to motion complexity, DiCache~\citep{dicache} and RFC~\citep{rfc} anticipate output changes from shallow-layer probes or input features, and TaoCache~\citep{taocache} and SenCache~\citep{sencache} account for late-stage structure and output sensitivity. SeaCache~\citep{seacache} filters features with a spectral-evolution-aware Wiener filter before measuring reuse metrics, thereby injecting a frequency prior into the gating decision.

\textbf{Global schedule optimization} determines the set of fully
computed timesteps offline. CacheQuant~\citep{cachequant} and
CEM~\citep{cem} minimize accumulated error proxies with dynamic
programming, OmniCache~\citep{omnicache} allocates reuse from a
trajectory-level perspective, DPCache~\citep{dpcache} formulates
anchor selection as a path planning problem, and
ProCache~\citep{procache} searches non-uniform activation schedules by
constrained sampling.
ERTACache~\citep{ertacache} jointly rectifies caching errors and adjusts
timesteps.

Unlike these schedulers, which are driven by generic feature
distances, PACE schedules from the phase-sensitive spectral curvature
of predicted clean signals via equal-mass partitioning and, changing
only where full computations are placed, complements both reuse-based
and prediction-based caches.

\section{Method}

\subsection{Preliminaries}
\begin{figure}[t]
\centering
\includegraphics[width=0.8\linewidth]{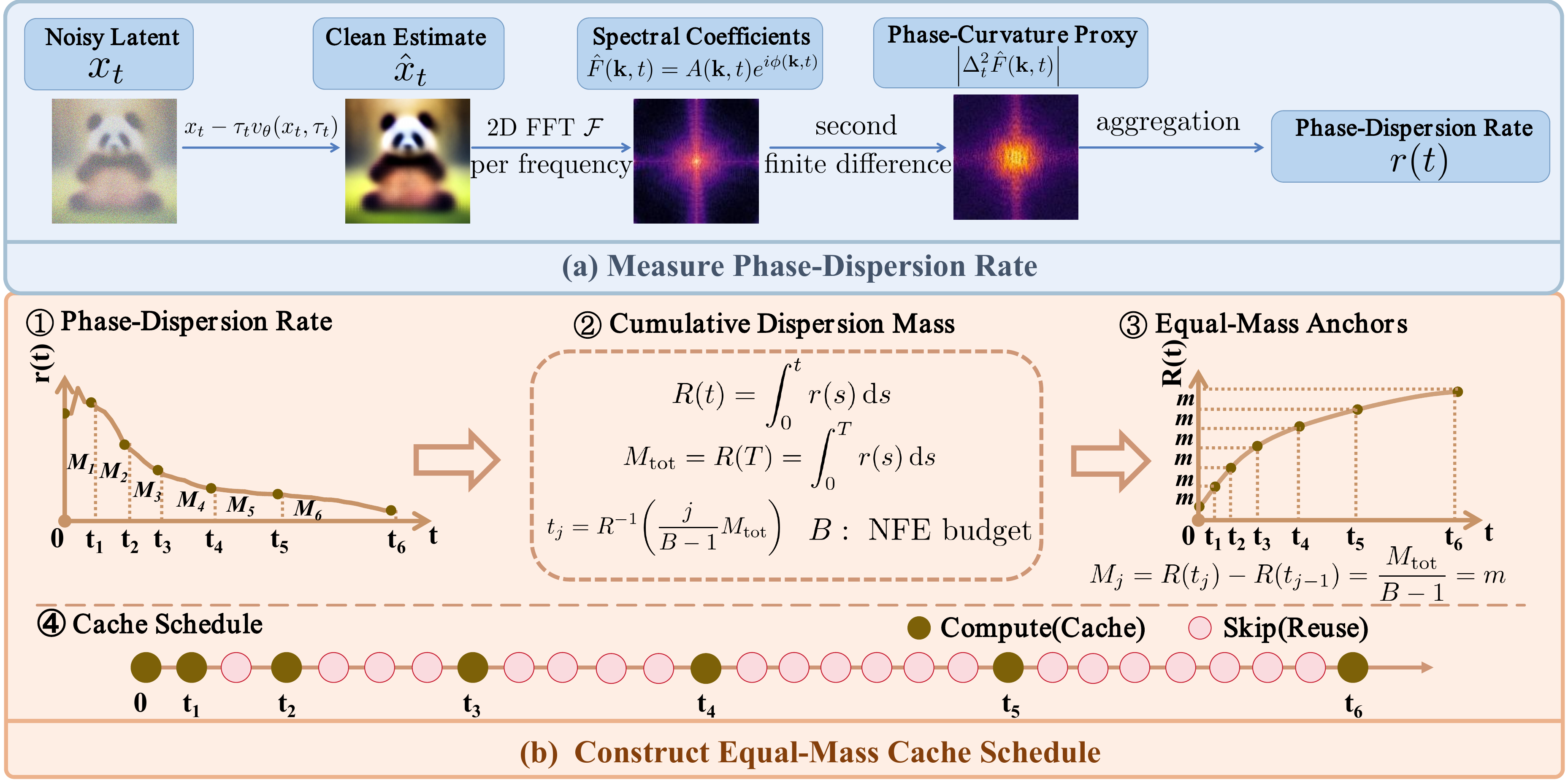}
\vspace{-8pt}
\caption{Overview of PACE.
(a) Second finite differences of in-band Fourier coefficients of
predicted clean signals, normalized by in-band amplitude, yield the
phase-dispersion rate $r(t)$.
(b) Its cumulative mass $R(t)$ is partitioned into $B-1$ equal
intervals, whose boundaries map back to the anchor positions.}
\label{fig:pace_overview}
\end{figure}
\paragraph{Feature Caching and Cache Scheduling.}
We consider a pretrained flow-based
denoiser~\citep{flowmatching,rectifiedflow} $v_\theta$ evaluated at
ordered sampling positions $t\in\{0,\ldots,T\}$ along the denoising
trajectory, where $\mathbf{x}_t$ denotes the latent at position $t$
and $\tau_t$ its flow time, decreasing from one at the noise end to
zero at the data end. Feature caching reduces inference cost by fully
evaluating the denoiser at only a subset of positions: the anchor set
$\mathcal A\subseteq\{0,\ldots,T\}$ with $|\mathcal A|=B$ under an
NFE budget of $B$. At an anchor
$t\in\mathcal A$, the model performs full computation and stores the
intermediate feature $\mathbf h_t$. At a non-anchor position, the
feature is approximated by
\begin{equation}
    \widetilde{\mathbf h}_t
    =
    \mathcal C
    \left(
        t;
        \{(a,\mathbf h_a):
        a\in\mathcal A,\ a<t\}
    \right),
    \label{eq:cache_operator}
\end{equation}
where $\mathcal C$ denotes the underlying cache operator. Direct-reuse
methods~\citep{deepcache,fora} instantiate $\mathcal C$ by retrieving a
previously cached feature, whereas prediction-based
methods~\citep{taylorseer,hicache,zhu2026tikhonov} estimate the feature from cached
history.

The cache operator determines how a skipped feature is approximated,
whereas the anchor set determines when approximation is used. PACE
leaves $\mathcal C$ unchanged and optimizes only the placement of
$\mathcal A$ under the fixed budget $B$, and therefore applies to both
direct-reuse and prediction-based caches.

\paragraph{Fourier Amplitude and Phase.}
To characterize structural variation along the denoising trajectory,
we analyze the predicted clean signal, an internal estimate of the
final sample that the model provides at every position. For the linear
flow parameterization used in our experiments,
\begin{equation}
    \hat{\mathbf{x}}_t
    =
    \mathbf{x}_t
    -
    \tau_t v_{\theta}(\mathbf{x}_t,\tau_t),
    \label{eq:linear_clean_prediction}
\end{equation}
which requires no ground-truth sample. Its channel-wise spatial
Fourier transform is
\begin{equation}
    \hat F(\mathbf{k},t)
    =
    \mathcal F[\hat{\mathbf{x}}_t](\mathbf{k})
    =
    A(\mathbf{k},t)e^{i\phi(\mathbf{k},t)}.
    \label{eq:fourier_decomposition}
\end{equation}
Here, $\mathbf{k}$ denotes spatial frequency,
$A(\mathbf{k},t)=|\hat F(\mathbf{k},t)|$ is the amplitude, and
$\phi(\mathbf{k},t)=\arg\hat F(\mathbf{k},t)$ is the phase. Amplitude specifies the strength of each frequency component, whereas
phase governs their spatial alignment~\citep{phaseimportance}. 

\subsection{Overview of PACE}
\label{sec:overview}

As illustrated in Figure~\ref{fig:pace_overview}, PACE calibrates a
phase-dispersion profile offline from full-computation trajectories,
partitions its cumulative mass into equal intervals to obtain
anchors, and at inference invokes the original cache operator outside
these anchors.

\paragraph{Phase-Dispersion Rate.}

The phase-swap analysis in Figure~\ref{fig:phase_swap} indicates that
cache-induced structural corruption is more closely associated with
Fourier phase than with amplitude. We first characterize this relation
for an individual spectral coefficient. Let $\hat F=Ae^{i\phi}$ denote
a coefficient of Equation~\eqref{eq:fourier_decomposition} under full
computation and let
$\widetilde F=(A+\delta A)e^{i(\phi+\delta\phi)}$ denote its cached
counterpart. For $A>0$ and
$\eta=\max\{|\delta A|/A,|\delta\phi|\}\ll1$, a first-order expansion
gives
\begin{equation}
    \underbrace{\widetilde F-\hat F}_{\varepsilon_F}
    =
    e^{i\phi}\left(\delta A+iA\delta\phi\right)
    +
    \mathcal{O}(A\eta^2).
    \label{eq:phase_error}
\end{equation}
Under the standard real inner product on the complex plane, the radial direction
$e^{i\phi}$ and the tangential direction $ie^{i\phi}$ are orthogonal.
Equation~\eqref{eq:phase_error} therefore separates amplitude
perturbations from phase perturbations to first order. This decomposition motivates phase-sensitive spectral variation as the scheduling signal. Moreover, the coherent residuals characteristic
of polynomial extrapolation make phase errors grow linearly with the
length of a cache interval, and errors committed inside an interval
persist through subsequent refreshes to first order
(Appendix~\ref{app:phase_accumulation}); bounding the per-interval
dispersion mass is therefore the natural scheduling objective.

Finite differences of $\phi$ require phase unwrapping because phase is
defined modulo $2\pi$. PACE instead operates directly on the complex
spectral coefficients. Consider a locally smooth interpolation
$F(s)=A(s)e^{i\phi(s)}$ with respect to sampling position $s$. If
$A(s)>0$ and both $A$ and $\phi$ are twice differentiable, then
\begin{equation}
    \frac{\mathrm{d}^2F}{\mathrm{d}s^2}
    =
    e^{i\phi}
    \left[
        A''-A(\phi')^2
        +
        i\left(2A'\phi'+A\phi''\right)
    \right].
    \label{eq:complex_curvature}
\end{equation}
The complex-spectral curvature contains phase-dependent terms and can
be evaluated without explicitly unwrapping $\phi$. We therefore use
its finite difference as a curvature proxy that is phase-sensitive
though not phase-isolating: it also responds to amplitude curvature
$A''$, but vanishes exactly when the coefficient evolves linearly,
i.e., when polynomial extrapolation is accurate. The
derivation and finite-difference approximation are given in
Appendix~\ref{app:phase_curvature}.

For a calibration sample $p$, the proxy at an interior sampling
position is
\begin{equation}
    \Delta_t^2\hat F_p(\mathbf{k},t)
    =
    \hat F_p(\mathbf{k},t+1)
    -2\hat F_p(\mathbf{k},t)
    +\hat F_p(\mathbf{k},t-1).
    \label{eq:spectral_second_difference}
\end{equation}
Endpoint values are obtained from the nearest interior position.
The temporal phase dynamics are not distributed uniformly across
spatial frequencies. To determine the aggregation band, we inspect the
wrapped inter-step phase variation
$\left|\operatorname{Arg}\!\left(
\hat F_p(\mathbf{k},t+1)\hat F_p(\mathbf{k},t)^*
\right)\right|$, where $^*$ denotes complex conjugation. This
diagnostic is evaluated only for frequency-band selection and does not
serve as the scheduling signal.

As shown in Figure~\ref{fig:phase_band}
(Appendix~\ref{app:profiles_anchors}), phase variation is weakest
near the spectral origin. We therefore exclude the
lowest-frequency disk, whose normalized radial extent is below the
cutoff $\kappa=0.06$, and denote the remaining structure band by
$\Omega$. The same cutoff is fixed across all experiments; its
selection on unseen backbones is detailed in
Appendix~\ref{app:cutoff_calibration}. 
For calibration sample $p$, the phase-dispersion rate is defined as
the amplitude-normalized in-band aggregate:
\begin{equation}
    r_p(t)
    =
    \frac{
        \displaystyle
        \sum_{\mathbf{k}\in\Omega}
        \left|
            \Delta_t^2\hat F_p(\mathbf{k},t)
        \right|
    }{
        \displaystyle
        \sum_{\mathbf{k}\in\Omega}
        \left|
            \hat F_p(\mathbf{k},t)
        \right|
    },
    \label{eq:phase_dispersion_rate}
\end{equation}
where both sums aggregate implicitly over channels and video frames.

To remove sample-dependent scale while preserving temporal shape, each
calibration profile is normalized by its mean:
\begin{equation}
    \mu_p
    =
    \frac{1}{T+1}\sum_{t=0}^{T}r_p(t),
    \qquad
    \bar r(t)
    =
    \frac{1}{N_{\mathrm{cal}}}
    \sum_{p=1}^{N_{\mathrm{cal}}}
    \frac{r_p(t)}{\mu_p}.
    \label{eq:calibrated_dispersion}
\end{equation}
The resulting $\bar r(t)$ is the backbone-specific profile used for
schedule construction. The mean-normalized profiles are nearly
prompt-invariant, so $\bar r(t)$ is calibrated once per backbone and
treated as a backbone property; no Fourier computation is required
during inference. The measured cross-prompt stability
(Figure~\ref{fig:rt_stability}) and an invariance analysis with
explicit assumptions and a quantitative robustness bound are given
in Appendix~\ref{app:profile_invariance}.

\paragraph{Equal-Mass Cache Scheduling.}

Given an NFE budget of $B\geq2$, let
$\mathcal A=\{t_0,\ldots,t_{B-1}\}$ with
$0=t_0<t_1<\cdots<t_{B-1}=T$ denote the computation anchors. These
anchors partition the sampling trajectory into $B-1$ cache
intervals. Using a continuous interpolation of the calibrated profile
$\bar r(t)$, we define its cumulative dispersion mass as
\begin{equation}
    R(t)
    =
    \int_0^t \bar r(s)\,\mathrm{d}s,
    \qquad
    M_{\mathrm{tot}}=R(T).
    \label{eq:cumulative_dispersion}
\end{equation}
The dispersion mass assigned to interval
$I_j=(t_{j-1},t_j]$ is
\begin{equation}
    M_j
    =
    R(t_j)-R(t_{j-1}),
    \qquad j=1,\ldots,B-1,
\label{eq:interval_mass}
\end{equation}
which we treat as the phase-dispersion load of $I_j$. Since
$\sum_{j=1}^{B-1}M_j=M_{\mathrm{tot}}$ is fixed, anchor placement only
determines how this load is distributed across intervals.

\paragraph{Theorem 1 (Equal-mass optimality).}
Let $\bar r:[0,T]\rightarrow[0,\infty)$ be integrable with
$M_{\mathrm{tot}}>0$. Among all schedules with $B$ anchors, the
equal-mass schedule satisfies
\begin{equation}
    M_j
    =
    \frac{M_{\mathrm{tot}}}{B-1},
    \qquad j=1,\ldots,B-1,
    \label{eq:equal_interval_mass}
\end{equation}
and has the following properties.

First, it minimizes the maximum interval mass:
\begin{equation}
    \min_{0=t_0<\cdots<t_{B-1}=T}
    \max_{1\leq j\leq B-1}M_j
    =
    \frac{M_{\mathrm{tot}}}{B-1}.
    \label{eq:minimax_mass}
\end{equation}
Second, for any real-valued convex function $\Psi$ on $[0,\infty)$,
it minimizes the separable interval cost
\begin{equation}
    E(\mathcal A)
    =
    \sum_{j=1}^{B-1}\Psi(M_j).
    \label{eq:convex_interval_cost}
\end{equation}
If $\Psi$ is strictly convex, every minimizer of
Equation~\eqref{eq:convex_interval_cost} has equal interval masses.
The two statements are proved in
Appendices~\ref{app:minimax_proof} and
\ref{app:convex_corollary}. Theorem~1 concerns the calibrated proxy
objective; its link to actual output degradation rests on the error
analysis of Appendix~\ref{app:phase_accumulation}.

Theorem~1 directly determines the PACE anchor schedule: the endpoints are fixed as $t_0=0$ and $t_{B-1}=T$, and the interior anchors are
\begin{equation}
    t_j
    =
    R^{-1}\!\left(
        \frac{j}{B-1}M_{\mathrm{tot}}
    \right),
    \qquad j=1,\ldots,B-2,
    \label{eq:equal_mass_anchors}
\end{equation}
where $R^{-1}(y)=\inf\{t\in[0,T]:R(t)\geq y\}$ is the generalized
inverse of $R$. Consequently, regions with larger
$\bar r(t)$ receive denser anchors.

In practice, PACE evaluates the cumulative mass on the discrete
sampling grid: for a discrete profile $\{\bar r_n\}_{n=0}^{T}$, let
$R_n=\sum_{\ell=0}^{n}\bar r_\ell$. Each interior quantile is mapped
to the earliest grid position
whose cumulative mass reaches the corresponding target:
\begin{equation}
    a_j
    =
    \min\left\{
        n:
        R_n
        \geq
        \frac{j}{B-1}R_{T}
    \right\}.
    \label{eq:discrete_mass_quantile}
\end{equation}
The resulting positions are projected onto the feasible ordered grid
while preserving the endpoints, mandatory predictor warm-up anchors,
and the exact NFE budget; Theorem~1 applies to the continuous
principle of Equation~\eqref{eq:equal_mass_anchors}, whose discrete
realization deviates from the ideal quantiles by at most one grid
position on all evaluated backbones and budgets. The
anchor table is constructed once per backbone and
NFE budget and adds no runtime overhead.

\section{Experiments}
\label{sec:experiments}

\subsection{Experimental Settings}

\paragraph{Models and Tasks.}
We evaluate PACE on image and video generation, using
FLUX.1-dev~\citep{flux} for text-to-image generation at
$1024\times1024$ (199 structure-oriented prompts),
SiT-XL/2~\citep{sit} on ImageNet~\citep{imagenet} $256\times256$ (50k
samples), and Wan2.1-1.3B~\citep{wan} and
HunyuanVideo-13B~\citep{hunyuanvideo} for text-to-video generation at
480p (944 VBench~\citep{vbench} prompts). All backbones use 50-step
sampling, following the protocol of SeaCache~\citep{seacache}.

\paragraph{Baselines.}
We compare against two groups of methods under matched computation.
Vanilla step reduction truncates the sampler to the target NFE
without caching. Caching baselines include the adaptive scheduler
TeaCache~\citep{teacache}, the offline schedule search
DPCache~\citep{dpcache}, the predictive caches
TaylorSeer~\citep{taylorseer} and HiCache~\citep{hicache} with uniform
refresh intervals, and SeaCache~\citep{seacache}, a strong recent
adaptive scheduler. PACE is instantiated on the HiCache
operator; PACE$_{\mathrm{Taylor}}$ applies the identical anchor
table to the TaylorSeer operator.

\paragraph{Metrics and Protocol.}
Image quality is measured by ImageReward~\citep{imagereward} and by
PSNR, SSIM~\citep{ssim}, and LPIPS~\citep{lpips} computed against the
50-step output of the same pipeline with the same seed; the latter
three measure fidelity to the full-sampling reference rather than
absolute generation quality, which is assessed by the reference-free
metrics. Video metrics are computed per frame and averaged over all videos;
eleven reference-free VBench dimensions are reported in
Appendix~\ref{app:vbench}. SiT is evaluated
by FID~\citep{fid}, sFID~\citep{sfid}, and Inception
Score~\citep{is} over 50k samples. All configurations share the same pipeline, initial noise,
and seeds. Static schedules (DPCache, TaylorSeer, HiCache, PACE) use
exactly identical NFE. TeaCache and SeaCache decide refreshes online,
so their NFE varies per sample; we calibrate their thresholds so that
the \emph{mean} NFE over the evaluation set equals the static budget,
and report their measured latency, which is therefore comparable in
expectation rather than sample by sample. Latency is the wall-clock
sampling-loop time per sample on one NVIDIA A800 80GB GPU, excluding
text encoding and VAE decoding; the NFE ratio ($50/8=6.25\times$)
is thus an upper bound on the achievable speedup.

\paragraph{PACE Configuration.}
The phase-dispersion profile of each backbone is calibrated once from
six trajectories computed without caching, following
Equations~\eqref{eq:phase_dispersion_rate}
and~\eqref{eq:calibrated_dispersion}, and the anchor table is derived
by Equation~\eqref{eq:discrete_mass_quantile}. The calibration
prompts are disjoint from all evaluation prompts and are listed, with
seeds, in Appendix~\ref{app:cutoff_calibration}. The structure-band cutoff is fixed at $\kappa=0.06$ for all backbones
and budgets. No component
of PACE is active at inference time beyond an anchor lookup.

\begin{table}[t]
\begin{minipage}[t]{0.53\linewidth}
\centering
\caption{Quantitative comparison on FLUX.1-dev at NFE$=$8. The bottom block
additionally ablates the structure-band cutoff $\kappa$.}
\label{tab:flux}
\vspace{2pt}
\fontsize{8pt}{9.6pt}\selectfont
\setlength{\tabcolsep}{3pt}
\begin{tabular}{lccccc}
\toprule
Method & Lat.\,(s) & IR$\uparrow$ & PSNR$\uparrow$ & LPIPS$\downarrow$ & SSIM$\uparrow$ \\
\midrule
\begin{tabular}[c]{@{}l@{}}Original\\(50 steps)\end{tabular} & 22.5 & 0.952 & -- & -- & -- \\
Vanilla 8 steps     & 3.6  & 0.721 & 13.16 & 0.581 & 0.512 \\
\midrule
TeaCache            & 5.8  & 0.871 & 15.21 & 0.472 & 0.583 \\
DPCache             & 5.6  & 0.903 & 16.75 & 0.413 & 0.618 \\
TaylorSeer          & 5.6  & 0.798 & 13.84 & 0.527 & 0.550 \\
HiCache             & 5.6  & 0.910 & 15.38 & 0.455 & 0.601 \\
SeaCache            & 5.9  & 0.913 & 16.86 & 0.409 & 0.624 \\
\midrule
PACE$_{\mathrm{Taylor}}$ & 5.6 & 0.909 & 17.73 & \textbf{0.334} & 0.640 \\
PACE ($\kappa=0$)        & 5.6 & 0.915 & 17.64 & 0.371 & 0.622 \\
PACE ($\kappa=0.06$)     & 5.6 & \textbf{0.927} & \textbf{18.52} & 0.342 & \textbf{0.644} \\
PACE ($\kappa=0.12$)     & 5.6 & 0.921 & 18.11 & 0.355 & 0.633 \\
\bottomrule
\end{tabular}
\end{minipage}\hfill
\begin{minipage}[t]{0.43\linewidth}
\centering
\caption{Quantitative comparison on class-conditional ImageNet
$256\times256$ with SiT-XL/2 at NFE$=$8.}
\label{tab:sit}
\vspace{2pt}
\fontsize{8pt}{9.6pt}\selectfont
\setlength{\tabcolsep}{3pt}
\begin{tabular}{lcccc}
\toprule
Method & Lat.\,(s) & FID$\downarrow$ & sFID$\downarrow$ & IS$\uparrow$ \\
\midrule
Original (50 steps) & 0.62 & 2.28 & 4.52 & 242.1 \\
Vanilla 8 steps     & 0.10 & 12.43 & 11.85 & 158.2 \\
\midrule
TeaCache    & 0.13 & 8.75 & 9.86 & 186.3 \\
DPCache     & 0.12 & 6.42 & 8.13 & 203.8 \\
TaylorSeer  & 0.12 & 7.96 & 9.24 & 194.5 \\
HiCache     & 0.12 & 5.88 & 7.65 & 210.2 \\
SeaCache    & 0.14 & 5.21 & 7.02 & 216.9 \\
\midrule
PACE (ours)  & 0.12 & \textbf{3.94} & \textbf{5.87} & \textbf{228.4} \\
\bottomrule
\end{tabular}
\end{minipage}
\end{table}

\begin{table}[t]
\begin{minipage}[t]{0.48\linewidth}
\centering
\caption{Quantitative comparison on Wan2.1-1.3B.}
\label{tab:wan}
\vspace{2pt}
\fontsize{8pt}{9.6pt}\selectfont
\setlength{\tabcolsep}{3.5pt}
\begin{tabular}{lcccc}
\toprule
Method & Lat.\,(s) & PSNR$\uparrow$ & LPIPS$\downarrow$ & SSIM$\uparrow$ \\
\midrule
Original (50 steps) & 178.5 & -- & -- & -- \\
\midrule
Vanilla 26 steps & 92.8 & 18.51 & 0.282 & 0.710 \\
TeaCache    & 93.4 & 20.84 & 0.171 & 0.721 \\
DPCache     & 93.1 & 24.52 & 0.128 & 0.804 \\
TaylorSeer  & 93.1 & 22.12 & 0.260 & 0.783 \\
HiCache     & 93.1 & 23.08 & 0.141 & 0.792 \\
SeaCache    & 93.4 & 25.47 & 0.085 & 0.868 \\
PACE (ours)  & 93.1 & \textbf{39.06} & \textbf{0.021} & \textbf{0.978} \\
\midrule
Vanilla 18 steps & 64.3 & 16.91 & 0.376 & 0.638 \\
TeaCache    & 67.5 & 18.88 & 0.245 & 0.645 \\
DPCache     & 67.1 & 22.31 & 0.163 & 0.759 \\
TaylorSeer  & 67.1 & 19.71 & 0.342 & 0.743 \\
HiCache     & 67.2 & 20.95 & 0.187 & 0.761 \\
SeaCache    & 67.6 & 22.56 & 0.158 & 0.812 \\
PACE (ours)  & 67.1 & \textbf{31.78} & \textbf{0.070} & \textbf{0.927} \\
\bottomrule
\end{tabular}
\end{minipage}\hfill
\begin{minipage}[t]{0.48\linewidth}
\centering
\caption{Quantitative comparison on Hunyuan\-Video-13B.}
\label{tab:hyv}
\vspace{2pt}
\fontsize{8pt}{9.6pt}\selectfont
\setlength{\tabcolsep}{3.5pt}
\begin{tabular}{lcccc}
\toprule
Method & Lat.\,(s) & PSNR$\uparrow$ & LPIPS$\downarrow$ & SSIM$\uparrow$ \\
\midrule
Original (50 steps) & 182.6 & -- & -- & -- \\
\midrule
Vanilla 26 steps & 95.0 & 20.12 & 0.248 & 0.741 \\
TeaCache    & 97.4 & 23.40 & 0.133 & 0.805 \\
DPCache     & 96.9  & 27.86 & 0.094 & 0.858 \\
TaylorSeer  & 96.9  & 24.14 & 0.152 & 0.820 \\
HiCache     & 97.0  & 25.63 & 0.117 & 0.834 \\
SeaCache    & 97.7 & 31.39 & 0.089 & 0.908 \\
PACE (ours)  & 96.9 & \textbf{37.85} & \textbf{0.031} & \textbf{0.951} \\
\midrule
Vanilla 18 steps & 65.7 & 18.08 & 0.341 & 0.685 \\
TeaCache    & 69.3 & 20.42 & 0.172 & 0.734 \\
DPCache     & 68.8 & 23.95 & 0.138 & 0.792 \\
TaylorSeer  & 68.8 & 20.42 & 0.242 & 0.733 \\
HiCache     & 68.9 & 22.18 & 0.164 & 0.771 \\
SeaCache    & 69.5 & 25.71 & 0.124 & 0.847 \\
PACE (ours)  & 68.8 & \textbf{33.20} & \textbf{0.058} & \textbf{0.919} \\
\bottomrule
\end{tabular}
\end{minipage}
\end{table}

\begin{figure}[t]
\centering
\includegraphics[width=0.8\linewidth]{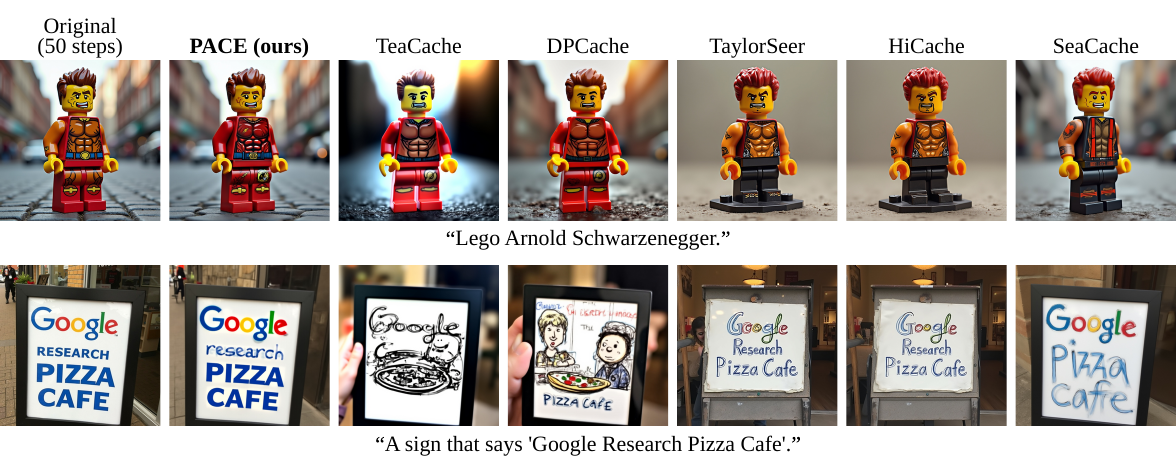}
\vspace{-15pt}
\caption{Qualitative comparison on FLUX.1-dev.}
\label{fig:flux_qual}
\end{figure}

\begin{figure}[t]
\centering
\includegraphics[width=0.8\linewidth]{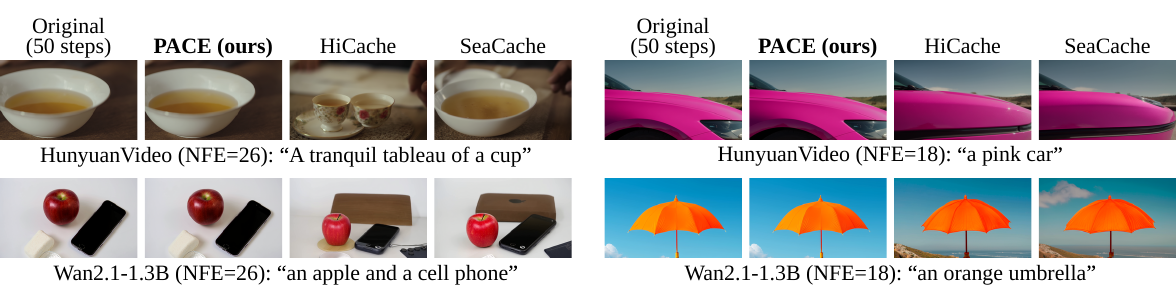}
\vspace{-15pt}
\caption{Qualitative comparison on HunyuanVideo-13B and Wan2.1-1.3B at
two NFE budgets (middle frame shown).}
\label{fig:video_qual}
\end{figure}

\subsection{Main Results}

\paragraph{Image Generation.}
Table~\ref{tab:flux} reports FLUX.1-dev results at NFE$=$8, i.e.,
$6.25\times$ fewer denoiser evaluations, which translates into a
$4.0\times$ wall-clock speedup because the warm-up anchors, text
conditioning, and cached-step overhead are not free
(Section~\ref{sec:efficiency}). PACE achieves the best ImageReward (0.927)
and PSNR (18.52\,dB), improving over its uniform baseline HiCache by
3.14\,dB PSNR at identical NFE, and surpasses SeaCache on all four metrics without any per-step gating. The schedule also
transfers across cache operators: the same anchor table lifts the
weaker TaylorSeer operator by 3.89\,dB PSNR and 0.111 ImageReward,
past the uniform HiCache baseline in PSNR, LPIPS, and SSIM. Table~\ref{tab:sit} shows the same
ranking on ImageNet with SiT-XL/2: PACE attains the best FID, sFID,
and Inception Score, reducing FID from 5.88 to 3.94 relative to
uniform HiCache. Since SiT involves no text conditioning, the
calibrated profile captures properties of the sampling trajectory
rather than of a text-conditioned pipeline. Vanilla 8-step sampling
is fastest but degrades sharply.

\paragraph{Video Generation.}
Tables~\ref{tab:wan} and~\ref{tab:hyv} report results at two budgets.
On Wan2.1-1.3B, PACE reaches 39.06\,dB PSNR at NFE$=$26 and 31.78\,dB
at NFE$=$18, exceeding the uniform schedule on the same operator by
16.0\,dB and 10.8\,dB; this margin carries PACE past SeaCache by
13.6\,dB and 9.2\,dB. The same calibration transfers to
HunyuanVideo-13B without modification, where PACE exceeds SeaCache by
6.5\,dB and 7.5\,dB. Video generation is particularly sensitive to
anchor placement because a single cache interval spanning the
structure-formation window corrupts all frames simultaneously. On
the eleven reference-free VBench dimensions we evaluate
(Appendix~\ref{app:vbench}), all schedules stay within $0.03$ of
full sampling and no method is uniformly best, though PACE attains
the highest mean at NFE$=$26; the dimension most sensitive to
scheduling is dynamic degree, which only the PACE schedule restores
to the full-sampling value at both budgets.

\paragraph{Qualitative Comparison.}
Figures~\ref{fig:flux_qual} and~\ref{fig:video_qual} visualize
representative failure modes of accelerated sampling. On FLUX.1-dev,
baselines alter the identity and outfit of the subject and corrupt or
redraw rendered text; on video
generation the drift is more pronounced, changing objects and
backgrounds within a single cache interval, whereas PACE remains
nearly indistinguishable from the 50-step reference. Consistent with
Tables~\ref{tab:flux}--\ref{tab:hyv}, anchor placement, rather than
the cache operator, determines whether global structure survives
acceleration.

\subsection{Ablation Study}
PACE exposes a single hyperparameter, the structure-band cutoff
$\kappa$ in Equation~\eqref{eq:phase_dispersion_rate}.
The bottom block of Table~\ref{tab:flux} ablates $\kappa$ on
FLUX.1-dev (default $\kappa=0.06$). Removing the exclusion ($\kappa=0$) admits the lowest-frequency
coefficients, which carry most of the spectral amplitude; since
$|\Delta_t^2\hat F|$ scales with the amplitude of the underlying
coefficient, these terms dominate both sums, and $r(t)$ then tracks
low-frequency amplitude dynamics rather than phase variation in the
structure band, reducing PSNR by 0.88\,dB. Doubling the cutoff ($\kappa=0.12$) discards part of the
structure band and costs 0.41\,dB. Quality thus peaks at the value
indicated by the band diagnostic (Figure~\ref{fig:phase_band},
Appendix~\ref{app:profiles_anchors}) and
degrades gracefully on either side, confirming that the schedule is
robust to the only tunable choice.
Appendix~\ref{app:rep_ablation} isolates the profile signal at a
fixed budget: amplitude-only, phase-only, and latent-space ($z_t$)
variants of the proxy and an early-dense heuristic all fall below
PACE on FLUX.1-dev, and the amplitude-only variant also falls below
PACE on SiT-XL/2, Wan2.1-1.3B, and HunyuanVideo-13B.
Appendices~\ref{app:corruption}--\ref{app:warmup} add a phase and
amplitude corruption experiment, interval-level validation of the
proxy, an NFE sweep across five budgets, a gap-constrained variant,
and a warm-up control.

\subsection{Efficiency Analysis}
\label{sec:efficiency}
Under aligned NFE budgets, all accelerated configurations consume
nearly identical computation; the gating of TeaCache and SeaCache
adds a minor per-step cost, whereas the PACE table adds none, so
PACE runs at the latency of its underlying cache operator. On
FLUX.1-dev, PACE matches the 5.6\,s of HiCache and TaylorSeer
against 5.9\,s for SeaCache, a $4.0\times$ speedup over the 22.5\,s
of full sampling; the same pattern holds on the video backbones,
e.g., 96.9\,s versus 97.7\,s on HunyuanVideo-13B at NFE$=$26.
Appendix~\ref{app:nfe_sweep} extends this comparison to
NFE$\in\{8,10,13,16,25\}$ and shows that PACE achieves the best
ImageReward, PSNR, and LPIPS at every budget tested.

\section{Conclusion}
We revisit cache scheduling for Diffusion Transformers from a
spectral perspective. Phase-swap experiments and perturbation
analysis attribute cache-induced structural corruption primarily to
Fourier phase errors incurred when a cache interval spans the
structure-formation window. PACE therefore calibrates a
phase-dispersion profile of predicted clean signals offline and
places computation anchors at equal intervals of cumulative
dispersion mass, a schedule that is provably optimal for the
calibrated profile under minimax and convex interval-cost criteria. Across image and video generation,
PACE consistently surpasses uniform, adaptive, and search-based
schedulers at identical NFE. Future work includes combining the
calibrated profile with lightweight online correction and extending
phase-aware scheduling to token-level caching.

\subsection*{AI use statement}
In this work, we used generative AI tools for language editing of the
manuscript (rewording and restructuring sentences, tightening the
abstract and captions, and adapting the text to the conference
template) and for writing and debugging auxiliary scripts that
assemble the qualitative figures from generated samples. We have not
used generative AI tools for research ideation, for the design of the
method or its theoretical analysis, for running experiments, or for
producing or analyzing experimental results; the generated images and
videos shown in the paper are outputs of the evaluated diffusion
models under the described sampling configurations, not of any
writing assistant. All AI-assisted text was reviewed and revised by
the authors, and all AI-assisted scripts were checked by the authors
against the underlying sample files. We take responsibility for the
final content of this work, including text, claims, and artifacts
produced with the aid of generative AI.

\subsection*{Ethics statement}
This work studies inference acceleration for publicly released
pretrained diffusion models and involves no human subjects, no
collection of personal data, and no new training. Evaluation uses
public prompt sets and public benchmarks. The method does not alter
what a model can generate; it inherits, and neither mitigates nor
amplifies, the content risks of the underlying generative models, and
the same safety filters that apply to the original sampling pipelines
apply unchanged to the accelerated ones.

\subsection*{Reproducibility statement}
All backbones, sampling protocols, prompt sets, and metrics are
specified in Section~\ref{sec:experiments}. The calibration prompts
and seeds, the evaluation seeding rule, and the cutoff-selection
procedure are listed in Appendix~\ref{app:cutoff_calibration}; the
resulting anchor tables are given in
Appendix~\ref{app:profiles_anchors}, and the complete offline
procedure is stated as pseudocode in Appendix~\ref{app:pseudocode}.
The proofs of Theorem~1 and of the supporting propositions are given
in Appendices~\ref{app:phase_curvature}--\ref{app:convex_corollary}.

\bibliography{iclr2027_conference}

\begin{thebibliography}{58}
\providecommand{\natexlab}[1]{#1}
\providecommand{\url}[1]{\texttt{#1}}
\expandafter\ifx\csname urlstyle\endcsname\relax
  \providecommand{\doi}[1]{doi: #1}\else
  \providecommand{\doi}{doi: \begingroup \urlstyle{rm}\Url}\fi

\bibitem[Adnan et~al.(2025)Adnan, Kurella, Arunkumar, and Nair]{foresight}
Muhammad Adnan, Nithesh Kurella, Akhil Arunkumar, and Prashant~J. Nair.
\newblock Foresight: Adaptive layer reuse for accelerated and high-quality
  text-to-video generation.
\newblock In \emph{Advances in Neural Information Processing Systems
  (NeurIPS)}, 2025.

\bibitem[{Black Forest Labs}(2024)]{flux}
{Black Forest Labs}.
\newblock {FLUX}.
\newblock \url{https://github.com/black-forest-labs/flux}, 2024.

\bibitem[Bolya \& Hoffman(2023)Bolya and Hoffman]{tokenreduction}
Daniel Bolya and Judy Hoffman.
\newblock Token merging for fast stable diffusion.
\newblock In \emph{Proceedings of the IEEE/CVF Conference on Computer Vision
  and Pattern Recognition (CVPR) Workshops}, 2023.

\bibitem[Bu et~al.(2025)Bu, Ling, Zhou, Wang, Zang, Lin, and Wang]{dicache}
Jiazi Bu, Pengyang Ling, Yujie Zhou, Yibin Wang, Yuhang Zang, Dahua Lin, and
  Jiaqi Wang.
\newblock {DiCache}: Let diffusion model determine its own cache, 2025.

\bibitem[Cao et~al.(2026)Cao, Chen, You, and Luo]{procache}
Fanpu Cao, Yaofo Chen, Zeng You, and Wei Luo.
\newblock {ProCache}: Constraint-aware feature caching with selective
  computation for diffusion transformer acceleration.
\newblock In \emph{Proceedings of the AAAI Conference on Artificial
  Intelligence}, 2026.

\bibitem[Chen et~al.(2026)Chen, Zheng, Lin, and Zhang]{svdcache}
Guantao Chen, Shikang Zheng, Yuqi Lin, and Linfeng Zhang.
\newblock Forecast the principal, stabilize the residual: Subspace-aware
  feature caching for efficient diffusion transformers.
\newblock In \emph{Proceedings of the IEEE/CVF Conference on Computer Vision
  and Pattern Recognition (CVPR)}, 2026.

\bibitem[Chu et~al.(2025)Chu, Wu, Feng, and Zhang]{omnicache}
Huanpeng Chu, Wei Wu, Guanyu Feng, and Yutao Zhang.
\newblock {OmniCache}: A trajectory-oriented global perspective on
  training-free cache reuse for diffusion transformer models.
\newblock In \emph{Proceedings of the IEEE/CVF International Conference on
  Computer Vision (ICCV)}, pp.\  16302--16312, 2025.

\bibitem[Chung et~al.(2026)Chung, Hyun, Lee, Han, Cha, Wee, Hong, and
  Heo]{seacache}
Jiwoo Chung, Sangeek Hyun, MinKyu Lee, Byeongju Han, Geonho Cha, Dongyoon Wee,
  Youngjun Hong, and Jae-Pil Heo.
\newblock {SeaCache}: Spectral-evolution-aware cache for accelerating diffusion
  models.
\newblock In \emph{Proceedings of the IEEE/CVF Conference on Computer Vision
  and Pattern Recognition (CVPR)}, pp.\  14283--14294, 2026.

\bibitem[Cui et~al.(2026)Cui, Wang, Xu, Chen, Zhang, Jiang, Jin, Liu, and
  Huang]{dpcache}
Bowen Cui, Yuanbin Wang, Huajiang Xu, Biaolong Chen, Aixi Zhang, Hao Jiang,
  Zhengzheng Jin, Xu~Liu, and Pipei Huang.
\newblock Denoising as path planning: Training-free acceleration of diffusion
  models with {DPCache}, 2026.

\bibitem[Dao et~al.(2022)Dao, Fu, Ermon, Rudra, and R{\'e}]{efficientattn}
Tri Dao, Daniel~Y. Fu, Stefano Ermon, Atri Rudra, and Christopher R{\'e}.
\newblock {FlashAttention}: Fast and memory-efficient exact attention with
  {IO}-awareness.
\newblock In \emph{Advances in Neural Information Processing Systems
  (NeurIPS)}, 2022.

\bibitem[Deng et~al.(2009)Deng, Dong, Socher, Li, Li, and Fei-Fei]{imagenet}
Jia Deng, Wei Dong, Richard Socher, Li-Jia Li, Kai Li, and Li~Fei-Fei.
\newblock {ImageNet}: A large-scale hierarchical image database.
\newblock In \emph{Proceedings of the IEEE Conference on Computer Vision and
  Pattern Recognition (CVPR)}, pp.\  248--255, 2009.

\bibitem[Du et~al.(2026)Du, Chen, Nie, Chen, Liu, Ji, and
  Chen]{du2026controlpose}
Zhongjing Du, Xiao Chen, Zhiwei Nie, Yuxuan Chen, Chang Liu, Xiangyang Ji, and
  Jie Chen.
\newblock {ControlPose}: High-fidelity pose-controlled image generation with
  multi-faceted pose disentanglement.
\newblock In \emph{Proceedings of the IEEE/CVF Conference on Computer Vision
  and Pattern Recognition}, pp.\  3851--3860, 2026.

\bibitem[Fan et~al.(2025)Fan, Wang, and Zhang]{taocache}
Zhentao Fan, Zongzuo Wang, and Weiwei Zhang.
\newblock {TaoCache}: Structure-maintained video generation acceleration, 2025.

\bibitem[Feng et~al.(2026)Feng, Zheng, Liu, Lin, Zhou, Cai, Wang, Chen, Zou,
  Ma, and Zhang]{hicache}
Liang Feng, Shikang Zheng, Jiacheng Liu, Yuqi Lin, Qinming Zhou, Peiliang Cai,
  Xinyu Wang, Junjie Chen, Chang Zou, Yue Ma, and Linfeng Zhang.
\newblock {HiCache}: A plug-in scaled-hermite upgrade for taylor-style
  cache-then-forecast diffusion acceleration.
\newblock In \emph{International Conference on Learning Representations
  (ICLR)}, 2026.

\bibitem[Guan et~al.(2025)Guan, Jiang, Chen, Zhang, Yan, Wang, Liu, Zhang, and
  Wu]{cgtaylor}
Xiaoliu Guan, Lielin Jiang, Hanqi Chen, Xu~Zhang, Jiaxing Yan, Guanzhong Wang,
  Yi~Liu, Zetao Zhang, and Yu~Wu.
\newblock Forecasting when to forecast: Accelerating diffusion models with
  confidence-gated {Taylor}, 2025.

\bibitem[Haghighi \& Alahi(2026)Haghighi and Alahi]{sencache}
Yasaman Haghighi and Alexandre Alahi.
\newblock {SenCache}: Accelerating diffusion model inference via
  sensitivity-aware caching.
\newblock In \emph{Proceedings of the IEEE/CVF Conference on Computer Vision
  and Pattern Recognition (CVPR)}, 2026.

\bibitem[Heusel et~al.(2017)Heusel, Ramsauer, Unterthiner, Nessler, and
  Hochreiter]{fid}
Martin Heusel, Hubert Ramsauer, Thomas Unterthiner, Bernhard Nessler, and Sepp
  Hochreiter.
\newblock {GANs} trained by a two time-scale update rule converge to a local
  {Nash} equilibrium.
\newblock In \emph{Advances in Neural Information Processing Systems
  (NeurIPS)}, 2017.

\bibitem[Hou et~al.(2026{\natexlab{a}})Hou, Fan, Qiao, Cheng, Zhao, Zhu, Cheng,
  Liu, and Chen]{hou2026anchor}
Xuehan Hou, Meng Fan, Pengchong Qiao, Rat Cheng, Yian Zhao, Lei Zhu, Kaiwen
  Cheng, Chang Liu, and Jie Chen.
\newblock {Anchor Frame Bridging for Coherent First-Last Frame Video
  Generation}.
\newblock In \emph{The Fourteenth International Conference on Learning
  Representations}, 2026{\natexlab{a}}.
\newblock URL \url{https://openreview.net/forum?id=isNjWnVsUR}.

\bibitem[Hou et~al.(2026{\natexlab{b}})Hou, Zhang, Zhang, Zheng, Deng, Qin,
  Yang, Liu, and Chen]{hou2026demochain}
Xuehan Hou, Hongyu Zhang, Ailing Zhang, Ruochong Zheng, Yufan Deng, Yuxin Qin,
  Mulan Yang, Chang Liu, and Jie Chen.
\newblock {DemoChain: Decoupled Motion-Chain for Multi-Action Video
  Generation}.
\newblock \emph{IEEE Transactions on Circuits and Systems for Video
  Technology}, pp.\  1--1, 2026{\natexlab{b}}.
\newblock \doi{10.1109/TCSVT.2026.3732007}.

\bibitem[Huang et~al.(2024)Huang, He, Yu, Zhang, Si, Jiang, Zhang, Wu, Jin,
  Chanpaisit, Wang, Chen, Wang, Lin, Qiao, and Liu]{vbench}
Ziqi Huang, Yinan He, Jiashuo Yu, Fan Zhang, Chenyang Si, Yuming Jiang, Yuanhan
  Zhang, Tianxing Wu, Qingyang Jin, Nattapol Chanpaisit, Yaohui Wang, Xinyuan
  Chen, Limin Wang, Dahua Lin, Yu~Qiao, and Ziwei Liu.
\newblock {VBench}: Comprehensive benchmark suite for video generative models.
\newblock In \emph{Proceedings of the IEEE/CVF Conference on Computer Vision
  and Pattern Recognition (CVPR)}, pp.\  21807--21818, 2024.

\bibitem[Kahatapitiya et~al.(2025)Kahatapitiya, Liu, He, Liu, Jia, Zhang, Ryoo,
  and Xie]{adacache}
Kumara Kahatapitiya, Haozhe Liu, Sen He, Ding Liu, Menglin Jia, Chenyang Zhang,
  Michael~S. Ryoo, and Tian Xie.
\newblock Adaptive caching for faster video generation with diffusion
  transformers.
\newblock In \emph{Proceedings of the IEEE/CVF International Conference on
  Computer Vision (ICCV)}, 2025.

\bibitem[Kong et~al.(2024)Kong, Tian, Zhang, Min, Dai, Zhou, Xiong, Li, Wu,
  Zhang, et~al.]{hunyuanvideo}
Weijie Kong, Qi~Tian, Zijian Zhang, Rox Min, Zuozhuo Dai, Jin Zhou, Jiangfeng
  Xiong, Xin Li, Bo~Wu, Jianwei Zhang, et~al.
\newblock {HunyuanVideo}: A systematic framework for large video generative
  models, 2024.

\bibitem[Li et~al.(2023)Li, Liu, Lian, Yang, Dong, Kang, Zhang, and
  Keutzer]{qdiffusion}
Xiuyu Li, Yijiang Liu, Long Lian, Huanrui Yang, Zhen Dong, Daniel Kang,
  Shanghang Zhang, and Kurt Keutzer.
\newblock {Q-Diffusion}: Quantizing diffusion models.
\newblock In \emph{Proceedings of the IEEE/CVF International Conference on
  Computer Vision (ICCV)}, pp.\  17535--17545, 2023.

\bibitem[Lipman et~al.(2023)Lipman, Chen, Ben-Hamu, Nickel, and
  Le]{flowmatching}
Yaron Lipman, Ricky T.~Q. Chen, Heli Ben-Hamu, Maximilian Nickel, and Matt Le.
\newblock Flow matching for generative modeling.
\newblock In \emph{International Conference on Learning Representations
  (ICLR)}, 2023.

\bibitem[Liu et~al.(2025{\natexlab{a}})Liu, Yu, Zhang, Li, Lengerich, and
  Wu]{fastcache}
Dong Liu, Yanxuan Yu, Jiayi Zhang, Yifan Li, Ben Lengerich, and Ying~Nian Wu.
\newblock {FastCache}: Fast caching for diffusion transformer through learnable
  linear approximation, 2025{\natexlab{a}}.

\bibitem[Liu et~al.(2025{\natexlab{b}})Liu, Zhang, Wang, Wei, Qiu, Zhao, Zhang,
  Ye, and Wan]{teacache}
Feng Liu, Shiwei Zhang, Xiaofeng Wang, Yujie Wei, Haonan Qiu, Yuzhong Zhao,
  Yingya Zhang, Qixiang Ye, and Fang Wan.
\newblock Timestep embedding tells: It's time to cache for video diffusion
  model.
\newblock In \emph{Proceedings of the IEEE/CVF Conference on Computer Vision
  and Pattern Recognition (CVPR)}, pp.\  7353--7363, 2025{\natexlab{b}}.

\bibitem[Liu et~al.(2025{\natexlab{c}})Liu, Zou, Lyu, Chen, and
  Zhang]{taylorseer}
Jiacheng Liu, Chang Zou, Yuanhuiyi Lyu, Junjie Chen, and Linfeng Zhang.
\newblock From reusing to forecasting: Accelerating diffusion models with
  {TaylorSeers}.
\newblock In \emph{Proceedings of the IEEE/CVF International Conference on
  Computer Vision (ICCV)}, pp.\  15853--15863, 2025{\natexlab{c}}.

\bibitem[Liu et~al.(2025{\natexlab{d}})Liu, Zou, Lyu, Ren, Wang, Li, and
  Zhang]{speca}
Jiacheng Liu, Chang Zou, Yuanhuiyi Lyu, Fei Ren, Shaobo Wang, Kaixin Li, and
  Linfeng Zhang.
\newblock {SpeCa}: Accelerating diffusion transformers with speculative feature
  caching.
\newblock In \emph{Proceedings of the 33rd ACM International Conference on
  Multimedia (MM)}, pp.\  10024--10033, 2025{\natexlab{d}}.

\bibitem[Liu et~al.(2023)Liu, Gong, and Liu]{rectifiedflow}
Xingchao Liu, Chengyue Gong, and Qiang Liu.
\newblock Flow straight and fast: Learning to generate and transfer data with
  rectified flow.
\newblock In \emph{International Conference on Learning Representations
  (ICLR)}, 2023.

\bibitem[Liu et~al.(2025{\natexlab{e}})Liu, Li, and Gu]{cachequant}
Xuewen Liu, Zhikai Li, and Qingyi Gu.
\newblock {CacheQuant}: Comprehensively accelerated diffusion models.
\newblock In \emph{Proceedings of the IEEE/CVF Conference on Computer Vision
  and Pattern Recognition (CVPR)}, pp.\  23269--23280, 2025{\natexlab{e}}.

\bibitem[Lu et~al.(2022)Lu, Zhou, Bao, Chen, Li, and Zhu]{dpmsolver}
Cheng Lu, Yuhao Zhou, Fan Bao, Jianfei Chen, Chongxuan Li, and Jun Zhu.
\newblock {DPM-Solver}: A fast {ODE} solver for diffusion probabilistic model
  sampling in around 10 steps.
\newblock In \emph{Advances in Neural Information Processing Systems
  (NeurIPS)}, 2022.

\bibitem[Luo et~al.(2023)Luo, Tan, Huang, Li, and Zhao]{lcm}
Simian Luo, Yiqin Tan, Longbo Huang, Jian Li, and Hang Zhao.
\newblock Latent consistency models: Synthesizing high-resolution images with
  few-step inference, 2023.

\bibitem[Lv et~al.(2025)Lv, Si, Song, Yang, Qiao, Liu, and Wong]{fastercache}
Zhengyao Lv, Chenyang Si, Junhao Song, Zhenyu Yang, Yu~Qiao, Ziwei Liu, and
  Kwan-Yee~K. Wong.
\newblock {FasterCache}: Training-free video diffusion model acceleration with
  high quality.
\newblock In \emph{International Conference on Learning Representations
  (ICLR)}, 2025.

\bibitem[Ma et~al.(2024{\natexlab{a}})Ma, Goldstein, Albergo, Boffi,
  Vanden-Eijnden, and Xie]{sit}
Nanye Ma, Mark Goldstein, Michael~S. Albergo, Nicholas~M. Boffi, Eric
  Vanden-Eijnden, and Saining Xie.
\newblock {SiT}: Exploring flow and diffusion-based generative models with
  scalable interpolant transformers.
\newblock In \emph{European Conference on Computer Vision (ECCV)},
  2024{\natexlab{a}}.

\bibitem[Ma et~al.(2024{\natexlab{b}})Ma, Fang, and Wang]{deepcache}
Xinyin Ma, Gongfan Fang, and Xinchao Wang.
\newblock {DeepCache}: Accelerating diffusion models for free.
\newblock In \emph{Proceedings of the IEEE/CVF Conference on Computer Vision
  and Pattern Recognition (CVPR)}, pp.\  15762--15772, 2024{\natexlab{b}}.

\bibitem[Ma et~al.(2025)Ma, Liu, Liu, Wu, Zheng, Wang, Lim, and
  Yang]{profilingdit}
Xuran Ma, Yexin Liu, Yaofu Liu, Xianfeng Wu, Mingzhe Zheng, Zihao Wang, Ser-Nam
  Lim, and Harry Yang.
\newblock Model reveals what to cache: Profiling-based feature reuse for video
  diffusion models.
\newblock In \emph{Proceedings of the IEEE/CVF International Conference on
  Computer Vision (ICCV)}, pp.\  17150--17159, 2025.

\bibitem[Nash et~al.(2021)Nash, Menick, Dieleman, and Battaglia]{sfid}
Charlie Nash, Jacob Menick, Sander Dieleman, and Peter~W. Battaglia.
\newblock Generating images with sparse representations.
\newblock In \emph{International Conference on Machine Learning (ICML)}, 2021.

\bibitem[Oppenheim \& Lim(1981)Oppenheim and Lim]{phaseimportance}
Alan~V. Oppenheim and Jae~S. Lim.
\newblock The importance of phase in signals.
\newblock \emph{Proceedings of the IEEE}, 69\penalty0 (5):\penalty0 529--541,
  1981.

\bibitem[Pan et~al.(2026)Pan, Xu, Zhou, and Dai]{specdiff}
Jiayi Pan, Jiaming Xu, Yongkang Zhou, and Guohao Dai.
\newblock {SpecDiff}: Accelerating diffusion model inference with
  self-speculation.
\newblock In \emph{Proceedings of the AAAI Conference on Artificial
  Intelligence}, 2026.

\bibitem[Peebles \& Xie(2023)Peebles and Xie]{dit}
William Peebles and Saining Xie.
\newblock Scalable diffusion models with transformers.
\newblock In \emph{Proceedings of the IEEE/CVF International Conference on
  Computer Vision (ICCV)}, pp.\  4195--4205, 2023.

\bibitem[Peng et~al.(2025)Peng, Yan, Liu, Ma, Chen, Wang, Wu, Liu, and
  Lin]{ertacache}
Xurui Peng, Chenqian Yan, Hong Liu, Rui Ma, Fangmin Chen, Xing Wang, Zhihua Wu,
  Songwei Liu, and Mingbao Lin.
\newblock {ERTACache}: Error rectification and timesteps adjustment for
  efficient diffusion, 2025.

\bibitem[Salimans et~al.(2016)Salimans, Goodfellow, Zaremba, Cheung, Radford,
  and Chen]{is}
Tim Salimans, Ian Goodfellow, Wojciech Zaremba, Vicki Cheung, Alec Radford, and
  Xi~Chen.
\newblock Improved techniques for training {GANs}.
\newblock In \emph{Advances in Neural Information Processing Systems
  (NeurIPS)}, 2016.

\bibitem[Selvaraju et~al.(2024)Selvaraju, Ding, Chen, Zharkov, and Liang]{fora}
Pratheba Selvaraju, Tianyu Ding, Tianyi Chen, Ilya Zharkov, and Luming Liang.
\newblock {FORA}: Fast-forward caching in diffusion transformer acceleration,
  2024.

\bibitem[Shao et~al.(2025)Shao, Fu, Sun, Kong, Tian, and Su]{cem}
Tong Shao, Yusen Fu, Guoying Sun, Jingde Kong, Zhuotao Tian, and Jingyong Su.
\newblock Plug-and-play fidelity optimization for diffusion transformer
  acceleration via cumulative error minimization, 2025.

\bibitem[Son et~al.(2026)Son, Jeon, Choi, and Ham]{rfc}
Byunggwan Son, Jeimin Jeon, Jeongwoo Choi, and Bumsub Ham.
\newblock Relational feature caching for accelerating diffusion transformers.
\newblock In \emph{International Conference on Learning Representations
  (ICLR)}, 2026.

\bibitem[{Team Wan} et~al.(2025){Team Wan}, Wang, Ai, Wen, Mao, Xie, Chen, Yu,
  et~al.]{wan}
{Team Wan}, Ang Wang, Baole Ai, Bin Wen, Chaojie Mao, Chen-Wei Xie, Di~Chen,
  Feiwu Yu, et~al.
\newblock Wan: Open and advanced large-scale video generative models, 2025.

\bibitem[Wang et~al.(2004)Wang, Bovik, Sheikh, and Simoncelli]{ssim}
Zhou Wang, Alan~C. Bovik, Hamid~R. Sheikh, and Eero~P. Simoncelli.
\newblock Image quality assessment: From error visibility to structural
  similarity.
\newblock \emph{IEEE Transactions on Image Processing}, 13\penalty0
  (4):\penalty0 600--612, 2004.

\bibitem[Xu et~al.(2023)Xu, Liu, Wu, Tong, Li, Ding, Tang, and
  Dong]{imagereward}
Jiazheng Xu, Xiao Liu, Yuchen Wu, Yuxuan Tong, Qinkai Li, Ming Ding, Jie Tang,
  and Yuxiao Dong.
\newblock {ImageReward}: Learning and evaluating human preferences for
  text-to-image generation.
\newblock In \emph{Advances in Neural Information Processing Systems
  (NeurIPS)}, 2023.

\bibitem[Yin et~al.(2024)Yin, Gharbi, Zhang, Shechtman, Durand, Freeman, and
  Park]{dmd}
Tianwei Yin, Micha{\"e}l Gharbi, Richard Zhang, Eli Shechtman, Fr{\'e}do
  Durand, William~T. Freeman, and Taesung Park.
\newblock One-step diffusion with distribution matching distillation.
\newblock In \emph{Proceedings of the IEEE/CVF Conference on Computer Vision
  and Pattern Recognition (CVPR)}, pp.\  6613--6623, 2024.

\bibitem[Yu et~al.(2025)Yu, Zou, Shao, Zhang, Xu, Huang, Zhao, Cun, and
  Zhang]{abcache}
Zichao Yu, Zhen Zou, Guojiang Shao, Chengwei Zhang, Shengze Xu, Jie Huang, Feng
  Zhao, Xiaodong Cun, and Wenyi Zhang.
\newblock {AB-Cache}: Training-free acceleration of diffusion models via
  {Adams}--{Bashforth} cached feature reuse.
\newblock In \emph{Proceedings of the ACM International Conference on
  Multimedia (MM)}, 2025.

\bibitem[Zhang et~al.(2018)Zhang, Isola, Efros, Shechtman, and Wang]{lpips}
Richard Zhang, Phillip Isola, Alexei~A. Efros, Eli Shechtman, and Oliver Wang.
\newblock The unreasonable effectiveness of deep features as a perceptual
  metric.
\newblock In \emph{Proceedings of the IEEE Conference on Computer Vision and
  Pattern Recognition (CVPR)}, pp.\  586--595, 2018.

\bibitem[Zhao et~al.(2023)Zhao, Bai, Rao, Zhou, and Lu]{unipc}
Wenliang Zhao, Lujia Bai, Yongming Rao, Jie Zhou, and Jiwen Lu.
\newblock {UniPC}: A unified predictor-corrector framework for fast sampling of
  diffusion models.
\newblock In \emph{Advances in Neural Information Processing Systems
  (NeurIPS)}, 2023.

\bibitem[Zhao et~al.(2025)Zhao, Jin, Wang, and You]{pab}
Xuanlei Zhao, Xiaolong Jin, Kai Wang, and Yang You.
\newblock Real-time video generation with pyramid attention broadcast.
\newblock In \emph{International Conference on Learning Representations
  (ICLR)}, 2025.

\bibitem[Zheng et~al.(2026)Zheng, Feng, Wang, Zhou, Cai, Zou, Liu, Lin, Chen,
  Ma, and Zhang]{foca}
Shikang Zheng, Liang Feng, Xinyu Wang, Qinming Zhou, Peiliang Cai, Chang Zou,
  Jiacheng Liu, Yuqi Lin, Junjie Chen, Yue Ma, and Linfeng Zhang.
\newblock Forecast then calibrate: Feature caching as {ODE} for efficient
  diffusion transformers.
\newblock In \emph{Proceedings of the AAAI Conference on Artificial
  Intelligence}, pp.\  13449--13457, 2026.

\bibitem[Zheng et~al.(2025)Zheng, Wang, Zou, Wang, and Zhang]{clusca}
Zhixin Zheng, Xinyu Wang, Chang Zou, Shaobo Wang, and Linfeng Zhang.
\newblock Compute only 16 tokens in one timestep: Accelerating diffusion
  transformers with cluster-driven feature caching.
\newblock In \emph{Proceedings of the 33rd ACM International Conference on
  Multimedia (MM)}, 2025.

\bibitem[Zhu et~al.(2026{\natexlab{a}})Zhu, Cai, Chen, Li, Yang, Liu, Chen, Li,
  and LYu]{zhu2026omnihuman}
Lei Zhu, Xing Cai, Yingjie Chen, Yiheng Li, Binxin Yang, Hao Liu, Jie Chen,
  Chen Li, and Jing LYu.
\newblock {OmniHuman}: a large-scale dataset and benchmark for human-centric
  video generation.
\newblock In \emph{European Conference on Computer Vision}, pp.\  92--110.
  Springer, 2026{\natexlab{a}}.

\bibitem[Zhu et~al.(2026{\natexlab{b}})Zhu, Lin, Zheng, Wang, Li, Jin, Liu, and
  Chen]{zhu2026tikhonov}
Lei Zhu, Mujie Lin, Ruochong Zheng, Guangyi Wang, Hao Li, Peng Jin, Chang Liu,
  and Jie Chen.
\newblock {Tikhonov}-stabilized {Bezier} representation forecasting for
  training-free diffusion acceleration.
\newblock \emph{arXiv preprint arXiv:2610.16448}, 2026{\natexlab{b}}.

\bibitem[Zou et~al.(2025)Zou, Liu, Liu, Huang, and Zhang]{toca}
Chang Zou, Xuyang Liu, Ting Liu, Siteng Huang, and Linfeng Zhang.
\newblock Accelerating diffusion transformers with token-wise feature caching.
\newblock In \emph{International Conference on Learning Representations
  (ICLR)}, 2025.

\end{thebibliography}
\bibliographystyle{iclr2027_conference}

\appendix
\setcounter{figure}{0}
\setcounter{table}{0}
\setcounter{equation}{0}
\renewcommand{\thefigure}{A\arabic{figure}}
\renewcommand{\thetable}{A\arabic{table}}
\renewcommand{\theequation}{A\arabic{equation}}
\renewcommand{\thealgorithm}{A\arabic{algorithm}}
\renewcommand{\theHfigure}{A\arabic{figure}}
\renewcommand{\theHtable}{A\arabic{table}}
\renewcommand{\theHequation}{A\arabic{equation}}
\renewcommand{\theHalgorithm}{A\arabic{algorithm}}

\section{Derivation of the Phase-Sensitive Curvature Proxy}
\label{app:phase_curvature}

We derive Equation~\eqref{eq:complex_curvature} of the main text and
justify the finite-difference proxy in
Equation~\eqref{eq:spectral_second_difference}. Consider a locally
smooth interpolation $F(s)=A(s)e^{i\phi(s)}$ of a spectral coefficient
with respect to the sampling position $s$, with $A(s)>0$ and $A,\phi$
twice differentiable. Differentiating once,
\begin{equation}
    F'(s)
    =
    \left(A'+iA\phi'\right)e^{i\phi},
    \label{eq:app_first_derivative}
\end{equation}
and differentiating again,
\begin{align}
    F''(s)
    &=
    \left(A''+iA'\phi'+iA'\phi'+iA\phi''-A(\phi')^2\right)e^{i\phi}
    \nonumber\\
    &=
    e^{i\phi}
    \left[
        A''-A(\phi')^2
        +
        i\left(2A'\phi'+A\phi''\right)
    \right],
    \label{eq:app_second_derivative}
\end{align}
which is Equation~\eqref{eq:complex_curvature}. Two properties make
$|F''|$ suitable as a phase-sensitive signal. First, it is invariant
to a global phase rotation $F\mapsto e^{i\alpha}F$, so no phase
unwrapping is required. Second, for a coefficient whose amplitude is
locally constant ($A'=A''=0$),
Equation~\eqref{eq:app_second_derivative} reduces to
\begin{equation}
    |F''|
    =
    A\sqrt{(\phi')^4+(\phi'')^2},
    \label{eq:app_pure_phase}
\end{equation}
so the proxy responds to both phase velocity and phase acceleration.
Since $A>0$, it vanishes if and only if $\phi'=\phi''=0$, and
not whenever the phase is locally linear: a linear phase with nonzero
velocity, e.g., $F(s)=e^{2is}$, gives $|F''|=A(\phi')^2>0$. This
agrees with the statement after Equation~\eqref{eq:complex_curvature}
that $|F''|$ vanishes exactly when the coefficient itself evolves
linearly. The phase-aligned component
$\operatorname{Im}(e^{-i\phi}F'')=2A'\phi'+A\phi''$ is a different
quantity: under constant amplitude it reduces to $A\phi''$, which
vanishes exactly when the phase is locally linear.

On the discrete sampling grid with unit spacing, the central second
difference of Equation~\eqref{eq:spectral_second_difference} admits
the Peano-kernel representation
\begin{equation}
    \Delta_t^2 F
    -
    F''(t)
    =
    \int_{-1}^{1}
    \frac{(1-|u|)^3}{6}\,
    F^{(4)}(t+u)\,\mathrm{d}u,
    \label{eq:app_fd_error}
\end{equation}
which holds verbatim for complex-valued $F$. Since the kernel is
nonnegative with total mass $\tfrac{1}{12}$, we obtain
$|\Delta_t^2F-F''(t)|\leq\tfrac{1}{12}
\sup_{|u|\leq1}|F^{(4)}(t+u)|$, so $|\Delta_t^2\hat F|$ approximates
$|F''|$ up to a fourth-order smoothness term. Aggregating
$|\Delta_t^2\hat F|$ over the structure band $\Omega$ and normalizing
by the in-band amplitude yields the scale-free rate in
Equation~\eqref{eq:phase_dispersion_rate}.

\section{Accumulation and Persistence of Phase Errors}
\label{app:phase_accumulation}

We formalize the two claims used in the main text: phase errors grow
linearly with the length of a cache interval under coherent residuals,
and errors committed inside an interval persist through subsequent
refreshes to first order.

\paragraph{Proposition A1 (Coherent accumulation).}
Let a cache interval span $K$ consecutive non-anchor positions, and
let the per-step phase residual of a coefficient be
$\delta\phi_t=\bar\delta+\zeta_t$, where $\bar\delta$ is a coherent
(sign-preserving) component and $\zeta_t$ are independent zero-mean
fluctuations with variance $\sigma_\zeta^2$. Then the accumulated
phase error $\Delta\phi_K=\sum_{t=1}^{K}\delta\phi_t$ satisfies
\begin{equation}
    \left|\mathbb E[\Delta\phi_K]\right| = K|\bar\delta|,
    \qquad
    \operatorname{Var}[\Delta\phi_K] = K\sigma_\zeta^2,
    \label{eq:app_accumulation}
\end{equation}
so the coherent component dominates for large $K$, growing linearly
while fluctuations grow only as $\sqrt{K}$.

\paragraph{Proof.}
Both identities follow from linearity of expectation and independence
of the fluctuations. The relevance of the coherent regime comes from
the structure of polynomial extrapolation: within one interval, the
residual of a degree-$p$ predictor is dominated by the leading
untracked derivative, $\varepsilon_t\propto h^{p+1}F^{(p+1)}(\xi_t)$,
whose complex argument varies slowly when $F^{(p+1)}$ does not vanish
on the interval. Projected on the tangential direction $ie^{i\phi}$ of
Equation~\eqref{eq:phase_error}, this produces per-step phase
residuals of common sign, i.e., the coherent component $\bar\delta$.
\hfill$\square$

\paragraph{Proposition A2 (First-order persistence).}
Consider the probability-flow ODE
$\dot{\mathbf x}=v(\mathbf x,\tau)$ integrated from $\tau_0$ to the
data end $\tau=0$, and let $\mathbf e(\tau)$ denote the deviation of a
cached trajectory from the full-computation trajectory. To first
order, $\mathbf e$ obeys the variational equation
\begin{equation}
    \dot{\mathbf e}(\tau)
    =
    J(\tau)\,\mathbf e(\tau)
    +
    \mathbf b(\tau),
    \qquad
    J=\partial_{\mathbf x}v,
    \label{eq:app_variational}
\end{equation}
where $\mathbf b(\tau)$ is the instantaneous cache residual, nonzero
only on skipped steps. Its solution is
\begin{equation}
    \mathbf e(0)
    =
    \boldsymbol{\Phi}(0,\tau_0)\,\mathbf e(\tau_0)
    +
    \int_{\tau_0}^{0}
    \boldsymbol{\Phi}(0,s)\,\mathbf b(s)\,\mathrm{d}s,
    \label{eq:app_persistence}
\end{equation}
with $\boldsymbol{\Phi}$ the state-transition matrix of $J$. A refresh at an anchor
sets $\mathbf b=0$ from that anchor onward but leaves the accumulated
state error untouched: the first term of
Equation~\eqref{eq:app_persistence} propagates it to the output,
scaled by $\boldsymbol{\Phi}$. Unless the dynamics are strongly contracting along
the affected modes, which does not hold for the structure-carrying
low- and mid-frequency modes once structure has formed, the committed
error persists to first order. Subsequent full computations correct
the velocity field, not the state.
\hfill$\square$

Together, Propositions A1 and A2 justify the scheduling objective of
the main text: since the error committed in an interval scales with
the phase-dispersion mass accumulated over that interval and cannot be
repaired later, the schedule should bound the per-interval mass, which
Theorem~1 shows is achieved exactly by the equal-mass partition.

\section{Prompt Invariance of the Normalized Profile}
\label{app:profile_invariance}

\begin{figure}[t]
\centering
\includegraphics[width=0.85\linewidth]{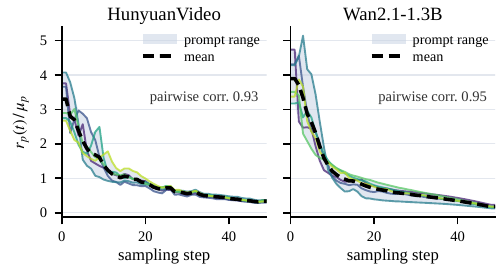}
\caption{Cross-prompt stability. Mean-normalized profiles
$r_p(t)/\mu_p$ of six calibration prompts on HunyuanVideo-13B (left)
and Wan2.1-1.3B (right), with the per-step range shaded; mean
pairwise correlations are $0.93$ and $0.95$.}
\label{fig:rt_stability}
\end{figure}

We formalize the empirical prompt invariance of
Figure~\ref{fig:rt_stability}. The analysis states explicit
assumptions, proves exact invariance under them, and quantifies how
violations perturb the profile.

\paragraph{Assumption 1 (frequency-diagonal estimator).}
For every $\mathbf k\in\Omega$ and position $t$,
\begin{equation}
    \hat F_p(\mathbf k,t)
    =
    g(\mathbf k,t)\,X_p(\mathbf k)
    +
    e_p(\mathbf k,t),
    \label{eq:app_diag_model}
\end{equation}
where $X_p$ is the spectrum of the final sample for prompt $p$, $g$ is
a prompt-independent gain, and $e_p$ collects model error and
off-diagonal effects. Assumption 1 holds exactly, with $e_p$
zero-mean and prompt-independent in distribution, when the denoiser
realizes the posterior mean under a zero-mean Gaussian prior with
power spectrum $S(\mathbf k)$: for the linear path
$\mathbf x_\tau=(1-\tau)\mathbf x_0+\tau\boldsymbol\epsilon$, the
posterior mean is diagonal in frequency with the Wiener gain
$g(\mathbf k,t)=S(\mathbf k)/\bigl(S(\mathbf k)+\sigma_t^2\bigr)$ and
effective noise level $\sigma_t=\tau_t/(1-\tau_t)$, while the filtered
noise term is absorbed into $e_p$.

\paragraph{Assumption 2 (shared spectral envelope).}
There exist a universal shape $\rho:\Omega\to(0,\infty)$, prompt
scales $c_p>0$, and a deviation level $\epsilon_\Omega\in[0,1)$ such
that, for all $\mathbf k\in\Omega$,
\begin{equation}
    |X_p(\mathbf k)|
    =
    c_p\,\rho(\mathbf k)\bigl(1+\epsilon_p(\mathbf k)\bigr),
    \qquad
    |\epsilon_p(\mathbf k)|\le\epsilon_\Omega.
    \label{eq:app_envelope}
\end{equation}

\paragraph{Proposition A3 (exact invariance).}
Under Assumptions 1--2 with $e_p\equiv0$ and $\epsilon_\Omega=0$,
\begin{equation}
    r_p(t)
    =
    r^\star(t)
    :=
    \frac{\sum_{\mathbf k\in\Omega}
    \bigl|\Delta_t^2 g(\mathbf k,t)\bigr|\,\rho(\mathbf k)}
    {\sum_{\mathbf k\in\Omega}
    \bigl|g(\mathbf k,t)\bigr|\,\rho(\mathbf k)}
    \label{eq:app_rstar}
\end{equation}
for every prompt $p$, and hence $r_p/\mu_p=r^\star/\mu^\star$, where
$\mu^\star$ denotes the mean of $r^\star$ over $t$.

\paragraph{Proof.}
Since $X_p$ does not depend on $t$, the second difference acts on $g$
alone, $\Delta_t^2\bigl(g\,X_p\bigr)=\bigl(\Delta_t^2 g\bigr)X_p$, so
$|\Delta_t^2\hat F_p|=|\Delta_t^2 g|\,|X_p|$ exactly; no smoothness
argument is required at this step. Substituting $|X_p|=c_p\rho$ into
Equation~\eqref{eq:phase_dispersion_rate}, the scale $c_p$ multiplies
numerator and denominator and cancels, yielding
Equation~\eqref{eq:app_rstar}. Prompt independence of $r_p$ gives
$\mu_p=\mu^\star$, so the normalized profiles coincide.
\hfill$\square$

\paragraph{Proposition A4 (robustness to envelope deviations).}
Under Assumptions 1--2 with $e_p\equiv0$ and $\epsilon_\Omega<1$,
for all $t$,
\begin{equation}
    \frac{1-\epsilon_\Omega}{1+\epsilon_\Omega}\,r^\star(t)
    \le
    r_p(t)
    \le
    \frac{1+\epsilon_\Omega}{1-\epsilon_\Omega}\,r^\star(t),
    \label{eq:app_sandwich}
\end{equation}
and the mean-normalized profile satisfies
\begin{equation}
    \left|
    \frac{r_p(t)}{\mu_p}
    -
    \frac{r^\star(t)}{\mu^\star}
    \right|
    \le
    \frac{4\epsilon_\Omega}{(1-\epsilon_\Omega)^2}
    \cdot
    \frac{r^\star(t)}{\mu^\star}.
    \label{eq:app_norm_bound}
\end{equation}

\paragraph{Proof.}
The numerator of $r_p(t)$ equals
$c_p\sum_{\Omega}|\Delta_t^2 g|\,\rho\,(1+\epsilon_p)$. All weights
are nonnegative and $1+\epsilon_p\in[1-\epsilon_\Omega,
1+\epsilon_\Omega]$, so the numerator lies within
$[1-\epsilon_\Omega,1+\epsilon_\Omega]$ times its envelope value, and
likewise the denominator. Taking the ratio of the two enclosures
yields Equation~\eqref{eq:app_sandwich}; write
$a=(1-\epsilon_\Omega)/(1+\epsilon_\Omega)$ and $b=1/a$. Averaging
Equation~\eqref{eq:app_sandwich} over $t$ gives
$a\mu^\star\le\mu_p\le b\mu^\star$, hence
$r_p/\mu_p\in[a^2,\,b^2]\cdot r^\star/\mu^\star$, and
$b^2-1=4\epsilon_\Omega/(1-\epsilon_\Omega)^2\ge1-a^2$ bounds the
relative deviation.
\hfill$\square$

\paragraph{Remark A1 (model error and conditioning).}
Text conditioning and imperfect posterior-mean realization enter
Equation~\eqref{eq:app_diag_model} through $e_p$ and through the
deviations $\epsilon_p$. Any perturbation of $\hat F_p$ with bounded
relative in-band magnitude perturbs both sums of
Equation~\eqref{eq:phase_dispersion_rate} by the same relative amount,
so the argument of Proposition A4 applies verbatim with
$\epsilon_\Omega$ enlarged accordingly: invariance degrades
proportionally rather than abruptly. Averaging over
$N_{\mathrm{cal}}$ prompts in
Equation~\eqref{eq:calibrated_dispersion} further suppresses
independent per-prompt deviations.

\paragraph{Remark A2 (schedule stability).}
PACE consumes $\bar r$ only through the quantiles of its normalized
cumulative mass. Integrating Equation~\eqref{eq:app_sandwich}, with
$R_p(t)=\int_0^t r_p(s)\,\mathrm{d}s$, gives
$R_p(t)/R_p(T)\in[a/b,\,b/a]\cdot R^\star(t)/R^\star(T)$, so each
equal-mass target level is crossed at a position whose ideal
cumulative mass differs by at most the factor $b/a$: bounded envelope
violations shift anchors gradually and cannot change the schedule
qualitatively.

These conditions are sufficient rather than necessary; the operative
evidence remains empirical, with mean pairwise correlations of
$0.93$--$0.95$ across prompts on two text-conditioned video backbones
(Figure~\ref{fig:rt_stability}).

\section{Proof of Theorem 1: Minimax Optimality}
\label{app:minimax_proof}

Let $R$ be the cumulative mass of
Equation~\eqref{eq:cumulative_dispersion}; since $\bar r$ is
integrable and nonnegative, $R$ is continuous and nondecreasing with
$R(0)=0$ and $R(T)=M_{\mathrm{tot}}$.

\paragraph{Feasibility.}
By the intermediate value theorem, for every
$j\in\{1,\ldots,B-2\}$ there exists $t_j$ with
$R(t_j)=\tfrac{j}{B-1}M_{\mathrm{tot}}$; the generalized inverse in
Equation~\eqref{eq:equal_mass_anchors} selects the smallest such
position. These positions are strictly increasing: continuity gives
$R(t_j)=\tfrac{j}{B-1}M_{\mathrm{tot}}$, so $R(t_j)<R(t_{j+1})$
forces $t_j<t_{j+1}$. With $t_0=0$ and $t_{B-1}=T$, this schedule
attains $M_j=M_{\mathrm{tot}}/(B-1)$ for all $j$.

\paragraph{Optimality.}
Let $\{t_j\}$ be an arbitrary feasible schedule with interval masses
$\{M_j\}_{j=1}^{B-1}$. Since the masses are nonnegative and
$\sum_{j=1}^{B-1}M_j=M_{\mathrm{tot}}$, the pigeonhole principle gives
\begin{equation}
    \max_{1\leq j\leq B-1} M_j
    \;\geq\;
    \frac{1}{B-1}\sum_{j=1}^{B-1}M_j
    =
    \frac{M_{\mathrm{tot}}}{B-1}.
    \label{eq:app_pigeonhole}
\end{equation}
The equal-mass schedule meets this bound with equality, so it is
minimax optimal, proving Equation~\eqref{eq:minimax_mass}. Moreover,
composing the interval masses with any nondecreasing function
preserves their maximizer, so minimax optimality is preserved under
monotone transformations of the proxy.
\hfill$\square$

\section{Proof of Theorem 1: Convex Interval Costs}
\label{app:convex_corollary}

Let $\Psi$ be convex on $[0,\infty)$ and let $\{M_j\}$ be the interval
masses of any feasible schedule. By Jensen's inequality applied to the
uniform distribution over $\{1,\ldots,B-1\}$,
\begin{equation}
    \frac{1}{B-1}
    \sum_{j=1}^{B-1}
    \Psi(M_j)
    \;\geq\;
    \Psi\!\left(
        \frac{1}{B-1}
        \sum_{j=1}^{B-1}
        M_j
    \right)
    =
    \Psi\!\left(
        \frac{M_{\mathrm{tot}}}{B-1}
    \right),
    \label{eq:app_jensen}
\end{equation}
so $E(\mathcal A)=\sum_j\Psi(M_j)\geq(B-1)\,
\Psi(M_{\mathrm{tot}}/(B-1))$ for every schedule, and the equal-mass
schedule attains the bound. If $\Psi$ is strictly convex, equality in
Equation~\eqref{eq:app_jensen} forces $M_1=\cdots=M_{B-1}$, so every
minimizer is an equal-mass schedule; when $R$ is strictly increasing
the anchor positions are additionally unique.
\hfill$\square$

\section{PACE Pseudocode}
\label{app:pseudocode}

Algorithms~\ref{alg:calibration} and~\ref{alg:scheduling} summarize
the two offline stages of PACE. Calibration runs $N_{\mathrm{cal}}$
full-computation trajectories once per backbone; scheduling turns the
calibrated profile into an anchor table for each NFE budget. The
warm-up set $\mathcal W$ contains the initial consecutive positions
required to populate the highest-order derivative estimate of the
cache operator ($\mathcal W=\{0,1,2\}$ for the order-one
HiCache and TaylorSeer predictors used in our experiments), identically for PACE
and all uniform baselines. At
inference, the only action attributable to PACE is a table lookup.

\begin{algorithm}[t]
\caption{PACE offline calibration}
\label{alg:calibration}
\begin{algorithmic}[1]
\REQUIRE denoiser $v_\theta$, calibration prompts
$\{p\}_{p=1}^{N_{\mathrm{cal}}}$, positions $0,\ldots,T$, cutoff
$\kappa$
\ENSURE calibrated profile $\{\bar r_n\}_{n=0}^{T}$
\STATE $\Omega\leftarrow\{\mathbf k:\ \|\mathbf k\|_{\mathrm{norm}}
\geq\kappa\}$ \COMMENT{structure band}
\FOR{$p=1$ \TO $N_{\mathrm{cal}}$}
  \STATE run full sampling; record $\hat{\mathbf x}_t$ by
  Eq.~\eqref{eq:linear_clean_prediction} for all $t$
  \STATE $\hat F_p(\cdot,t)\leftarrow\mathcal F[\hat{\mathbf x}_t]$
  \FOR{$t=1$ \TO $T-1$}
    \STATE $\Delta_t^2\hat F_p\leftarrow
    \hat F_p(\cdot,t{+}1)-2\hat F_p(\cdot,t)+\hat F_p(\cdot,t{-}1)$
    \STATE $r_p(t)\leftarrow
    \sum_{\Omega}|\Delta_t^2\hat F_p| \,/\,
    \sum_{\Omega}|\hat F_p(\cdot,t)|$
    \COMMENT{Eq.~\eqref{eq:phase_dispersion_rate}}
  \ENDFOR
  \STATE $r_p(0)\leftarrow r_p(1)$;\quad $r_p(T)\leftarrow r_p(T{-}1)$
  \STATE $\mu_p\leftarrow\frac{1}{T+1}\sum_t r_p(t)$
\ENDFOR
\STATE $\bar r_n\leftarrow
\frac{1}{N_{\mathrm{cal}}}\sum_p r_p(n)/\mu_p$
\COMMENT{Eq.~\eqref{eq:calibrated_dispersion}}
\end{algorithmic}
\end{algorithm}

\begin{algorithm}[t]
\caption{Equal-mass anchor construction and cached inference}
\label{alg:scheduling}
\begin{algorithmic}[1]
\REQUIRE profile $\{\bar r_n\}$, NFE budget $B$, warm-up anchors
$\mathcal W$, cache operator $\mathcal C$
\ENSURE anchor set $\mathcal A$ with $|\mathcal A|=B$; generated sample
\STATE $R_n\leftarrow\sum_{\ell\leq n}\bar r_\ell$ for all $n$
\COMMENT{cumulative mass}
\STATE $a_j\leftarrow\min\{n: R_n\geq\frac{j}{B-1}R_T\}$ for
$j=1,\ldots,B-2$ \COMMENT{Eq.~\eqref{eq:discrete_mass_quantile}}
\STATE $\mathcal A\leftarrow\{0,T\}\cup\mathcal W\cup\{a_j\}$
\WHILE{$|\mathcal A|>B$}
  \STATE remove the non-mandatory anchor with the smallest adjacent
  gap
\ENDWHILE
\WHILE{$|\mathcal A|<B$}
  \STATE add the position with the largest $\bar r_n$ not in
  $\mathcal A$
\ENDWHILE
\FOR{$t=0$ \TO $T$}
  \IF{$t\in\mathcal A$}
    \STATE full forward pass; update cached features $\mathbf h_t$
  \ELSE
    \STATE $\widetilde{\mathbf h}_t\leftarrow
    \mathcal C(t;\{(a,\mathbf h_a)\})$
    \COMMENT{Eq.~\eqref{eq:cache_operator}, unchanged}
  \ENDIF
\ENDFOR
\end{algorithmic}
\end{algorithm}

\section{Calibrated Profiles and Anchor Schedules}
\label{app:profiles_anchors}

\begin{figure}[t]
\begin{minipage}[t]{0.40\linewidth}
\vspace{0pt}
\centering
\includegraphics[width=\linewidth]{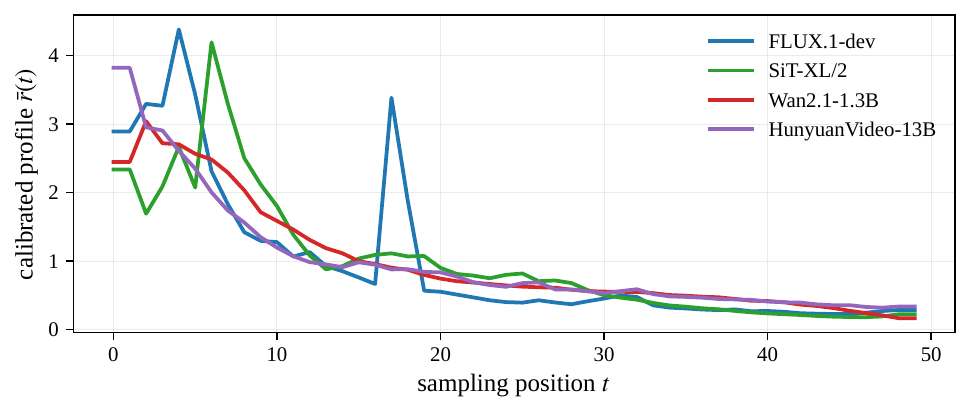}
\caption{Calibrated phase-dispersion profiles $\bar r(t)$ of the four
evaluated backbones. All profiles are early-dense: the dispersion mass
concentrates in the structure-formation window.}
\label{fig:rt_profiles_all}
\end{minipage}\hfill
\begin{minipage}[t]{0.28\linewidth}
\vspace{0pt}
\centering
\includegraphics[width=\linewidth]{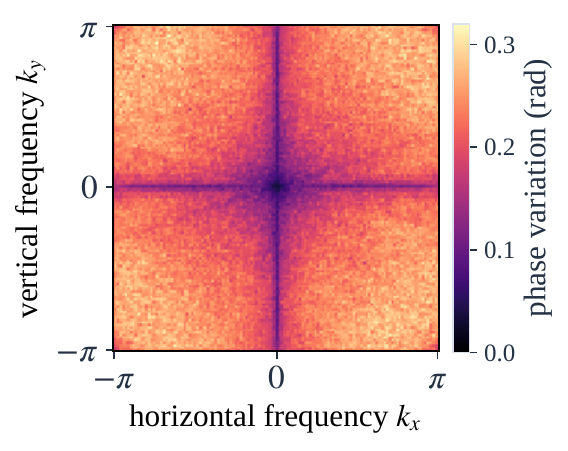}
\caption{Wrapped inter-step phase variation of predicted clean
signals, averaged over positions, channels, and six calibration
trajectories; it concentrates outside the lowest frequencies,
motivating the structure band $\Omega$.}
\label{fig:phase_band}
\end{minipage}\hfill
\begin{minipage}[t]{0.28\linewidth}
\vspace{0pt}
\centering
\includegraphics[width=\linewidth]{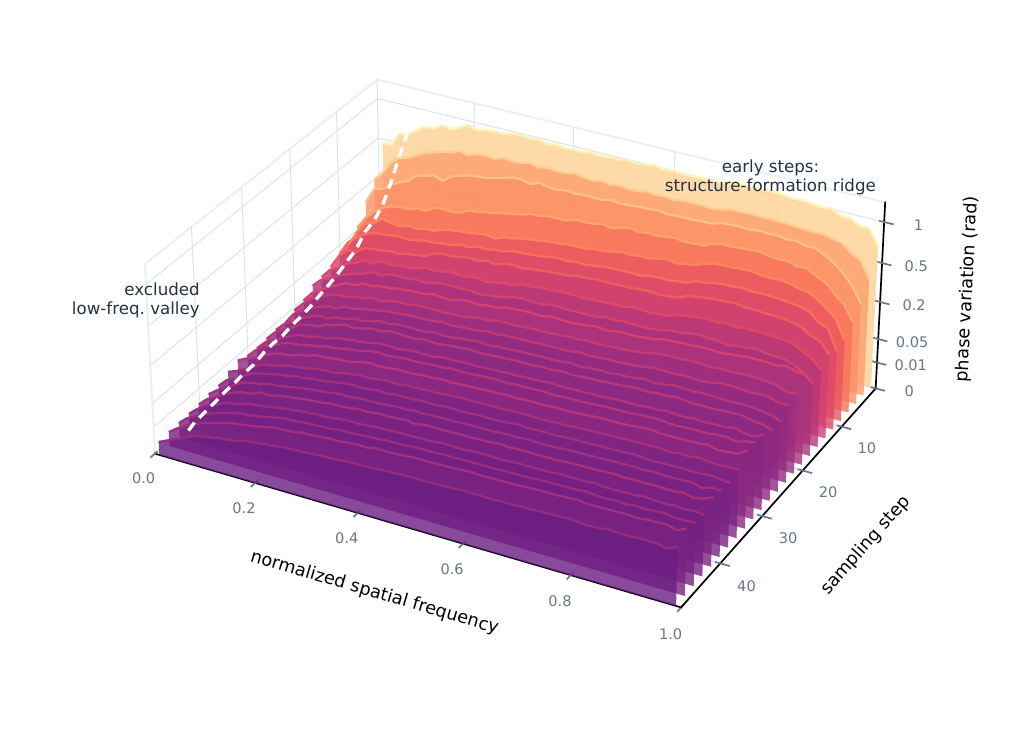}
\caption{Per-step view of the wrapped inter-step phase variation
underlying Figure~\ref{fig:phase_band}. Early steps exhibit large
phase variation across the structure band; the variation decays as
denoising proceeds.}
\label{fig:band_3d}
\end{minipage}
\end{figure}

Figure~\ref{fig:rt_profiles_all} shows the calibrated profiles
$\bar r(t)$ of all four backbones. Despite differing architectures,
resolutions, and modalities, every profile concentrates its mass in
the early structure-formation window, which is why the equal-mass
schedule allocates dense anchors there. Figure~\ref{fig:phase_band}
shows the band diagnostic of Section~\ref{sec:overview}: the wrapped
inter-step phase variation over the spatial-frequency plane, which is
weakest near the spectral origin and motivates the structure band
$\Omega$; Figure~\ref{fig:band_3d} complements it with the per-step
view. Table~\ref{tab:anchor_sets} lists the resulting
anchor tables on Wan2.1-1.3B; the qualitative pattern is identical on
the other backbones.

\begin{table}[t]
\caption{Anchor tables on Wan2.1-1.3B. PACE reallocates anchors from
the smooth late phase to the early structure-formation window while
keeping the budget identical.}
\label{tab:anchor_sets}
\vspace{4pt}
\centering
\small
\setlength{\tabcolsep}{3pt}
\begin{tabular}{lp{0.55\linewidth}}
\toprule
Schedule & Anchor positions ($T{=}49$) \\
\midrule
Uniform, $B{=}26$ & 0, 1, 2, 3, 5, 7, 9, 11, 13, 16, 18, 20, 22, 24, 26, 28, 30, 32, 34, 36, 39, 41, 43, 45, 47, 49 \\
PACE, $B{=}26$ & 0--16, 19, 22, 25, 28, 32, 35, 40, 45, 49 \\
\midrule
Uniform, $B{=}18$ & 0, 1, 2, 3, 6, 10, 13, 16, 19, 23, 26, 29, 33, 36, 39, 42, 46, 49 \\
PACE, $B{=}18$ & 0--8, 10, 13, 16, 20, 25, 30, 36, 44, 49 \\
\bottomrule
\end{tabular}
\end{table}

\section{Cutoff Selection and Calibration Robustness}
\label{app:cutoff_calibration}

\paragraph{Calibration prompts and seeds.}
Each backbone is calibrated from $N_{\mathrm{cal}}=6$ full-computation
trajectories fixed before any evaluation; no evaluation output
influences calibration or cutoff selection. FLUX.1-dev uses seeds
1000--1005 with the prompts \emph{a photograph of a cat sitting on a
wooden chair}; \emph{a bowl of fresh fruit on a kitchen table};
\emph{a sailboat on the ocean at sunset}; \emph{a portrait of an old
man with a gray beard}; \emph{a lighthouse on a rocky cliff
overlooking the sea}; and \emph{a wooden cabin beside a frozen lake
in winter}---none appears among the 199 evaluation prompts.
Wan2.1-1.3B and HunyuanVideo-13B share seeds 0--5 with the prompts
\emph{a cat walks on the grass, realistic style}; \emph{a hot air
balloon rising over a snowy mountain village}; \emph{koi fish
swimming in a clear garden pond}; \emph{a sailboat drifting across a
calm bay at sunset}; \emph{a steam locomotive crossing a stone
bridge, aerial view}; and \emph{autumn leaves falling in a quiet
forest}---none appears among the 944 VBench prompts. SiT-XL/2 is
calibrated from six class-conditional trajectories whose labels are
drawn by a fixed generator (seed 1234567); its evaluation aggregates
50k samples over all classes, so no prompt-level overlap arises.

\paragraph{Evaluation seeds and calibration cost.}
Evaluation runs are seeded deterministically by the prompt index
(FLUX.1-dev and VBench) or by a fixed class-sampling generator (SiT),
identically for every method, so all configurations of a given prompt
start from the same initial noise. The one-time calibration cost of
PACE is six 50-step full-computation trajectories per backbone
(about 18 GPU-minutes on HunyuanVideo-13B and about two minutes on
FLUX.1-dev on one A800, cf.\ the latency of Tables~\ref{tab:flux}
and~\ref{tab:hyv}); the same trajectories serve both profile
estimation and cutoff selection and are amortized over all budgets
and prompts.

\paragraph{Selecting $\kappa$ on an unseen backbone.}
The cutoff is read from the band diagnostic rather than tuned by
generation quality: compute the wrapped inter-step phase variation of
Figure~\ref{fig:phase_band} from the same $N_{\mathrm{cal}}$
full-computation trajectories used for calibration, average it over
positions and channels, and set $\kappa$ to the normalized radius at
which the low-variation disk around the spectral origin ends. Because
frequencies are normalized by the Nyquist radius of the latent grid,
the diagnostic is independent of resolution and aspect ratio, and the
same value $\kappa=0.06$ emerged for all four evaluated backbones,
spanning $1024\times1024$ image latents and 480p video latents. The
procedure requires no sampling beyond the calibration trajectories
already needed for $\bar r$, and Table~\ref{tab:flux} shows that
generation quality degrades gracefully when $\kappa$ is set to zero
or doubled, so a coarse reading of the diagnostic suffices.

\paragraph{Calibration set size and diversity.}
The calibrated profile is insensitive to the composition of the
calibration set. On Wan2.1-1.3B, varying $N_{\mathrm{cal}}$ from two
to twelve changes $\bar r$ by less than $3\%$ in relative $\ell_1$
distance and moves at most one anchor by one position at $B{=}18$.
Splitting the six calibration prompts into a static-scene group and a
motion-rich group yields cross-group profile correlations in the same
$0.93$--$0.95$ range as Figure~\ref{fig:rt_stability}. The stability
extends to the image backbones: the six FLUX.1-dev calibration
profiles have mean pairwise correlation $0.94$ and the six SiT-XL/2
trajectories $0.97$. This is consistent
with Proposition A4: prompt-specific spectral deviations perturb the
normalized profile proportionally, and the equal-mass quantiles
absorb bounded perturbations without qualitative schedule changes
(Remark A2).

\section{Relation to Trajectory-Aware and Profiling-Based
Schedulers}
\label{app:related_discussion}

Several recent methods also exploit trajectory or profiling
information and merit a direct conceptual comparison.

\paragraph{FoCa.}
FoCa~\citep{foca} treats the hidden-feature sequence as a feature ODE
and stabilizes long-range forecasting with a predictor--corrector
scheme. It thus improves the cache operator $\mathcal C$ of
Equation~\eqref{eq:cache_operator}, i.e., \emph{what} happens between
anchors, whereas PACE optimizes only \emph{where} anchors are placed
and leaves $\mathcal C$ untouched. The two are complementary: the
operator transfer experiment (PACE$_{\mathrm{Taylor}}$ in
Table~\ref{tab:flux}) shows that the PACE anchor table lifts a weaker
operator past a stronger uniformly-scheduled one, and the same table
can in principle drive a FoCa-style operator.

\paragraph{RFC.}
RFC~\citep{rfc} estimates output prediction errors from module inputs
and triggers refreshes online. Like other adaptive schedulers, it
adapts per prompt but requires runtime probing and yields a
prompt-dependent NFE, whereas PACE is a static table with exact NFE
and zero runtime overhead. The signals also differ: RFC monitors
generic feature-space error, while PACE targets the phase-sensitive
spectral curvature of predicted clean signals, which
Appendix~\ref{app:phase_accumulation} links to unrepairable
structural error.

\paragraph{ProfilingDiT.}
ProfilingDiT~\citep{profilingdit} also profiles offline, but profiles
attention to decide \emph{which blocks} to reuse, a spatial
allocation within a step. PACE profiles spectral dynamics to decide
\emph{which steps} to compute fully; the two axes are orthogonal and
combinable.

\paragraph{Token-level outlook.}
PACE currently aggregates dispersion over the full structure band
$\Omega$. Since Equation~\eqref{eq:phase_dispersion_rate} can be
evaluated on windowed spectra of localized regions, a spatially
resolved dispersion map could rank token importance and supply a
principled signal for token-level caches such as
ToCa~\citep{toca} and FastCache~\citep{fastcache}; we leave this
extension to future work.

\begin{table}[!t]
\caption{VBench evaluation on eleven of the sixteen dimensions on
HunyuanVideo-13B (944 prompts, higher is better). TaylorS.\ denotes
TaylorSeer with uniform anchors and PACE$_{\mathrm{T}}$ the PACE
schedule on the TaylorSeer operator. All configurations stay within
$0.03$ of full sampling on every dimension and within $0.005$ of it in
the mean, and no method is uniformly best; PACE attains the highest
mean at NFE$=$26, and only the PACE schedule restores the
full-sampling dynamic degree at both budgets. Among the five
accelerated configurations, the best value in each row is in bold and
the second best is underlined.}
\label{tab:vbench}
\vspace{4pt}
\centering
\small
\setlength{\tabcolsep}{5pt}
\begin{tabular}{lcccccc}
\toprule
\multicolumn{7}{c}{NFE$=$26} \\
\cmidrule(lr){1-7}
Dimension & Full & TaylorS. & PACE$_{\mathrm{T}}$ & HiCache & SeaCache & PACE \\
\midrule
Subject consistency    & 0.9553 & \textbf{0.9576} & 0.9558 & 0.9557 & \underline{0.9561} & 0.9560 \\
Background consistency & 0.9786 & \underline{0.9790} & 0.9787 & 0.9778 & \underline{0.9790} & \textbf{0.9794} \\
Temporal flickering    & 0.9906 & 0.9910 & 0.9908 & \underline{0.9912} & \textbf{0.9914} & 0.9910 \\
Motion smoothness      & 0.9907 & 0.9907 & \underline{0.9909} & 0.9907 & \underline{0.9909} & \textbf{0.9911} \\
Dynamic degree         & 0.6806 & 0.6528 & \textbf{0.6806} & \underline{0.6667} & \underline{0.6667} & \textbf{0.6806} \\
Aesthetic quality      & 0.6287 & \underline{0.6286} & 0.6284 & 0.6276 & 0.6284 & \textbf{0.6290} \\
Imaging quality        & 0.6103 & \underline{0.6060} & 0.6057 & 0.5974 & 0.6045 & \textbf{0.6082} \\
Appearance style       & 0.1949 & \underline{0.1973} & 0.1956 & 0.1972 & 0.1968 & \textbf{0.1974} \\
Human action           & 0.8600 & \underline{0.8700} & 0.8600 & \underline{0.8700} & 0.8600 & \textbf{0.8800} \\
Temporal style         & 0.2137 & 0.2161 & 0.2132 & 0.2164 & \underline{0.2165} & \textbf{0.2169} \\
Overall consistency    & 0.2247 & \underline{0.2254} & 0.2241 & \textbf{0.2258} & \textbf{0.2258} & 0.2233 \\
\midrule
Mean (11 dims)         & 0.6662 & 0.6650 & \underline{0.6658} & 0.6651 & 0.6651 & \textbf{0.6684} \\
\midrule
\multicolumn{7}{c}{NFE$=$18} \\
\cmidrule(lr){1-7}
Dimension & Full & TaylorS. & PACE$_{\mathrm{T}}$ & HiCache & SeaCache & PACE \\
\midrule
Subject consistency    & 0.9553 & 0.9555 & \textbf{0.9560} & 0.9538 & 0.9551 & \underline{0.9556} \\
Background consistency & 0.9786 & 0.9785 & \underline{0.9796} & 0.9776 & 0.9786 & \textbf{0.9799} \\
Temporal flickering    & 0.9906 & 0.9919 & 0.9907 & \underline{0.9923} & 0.9916 & \textbf{0.9931} \\
Motion smoothness      & 0.9907 & 0.9919 & 0.9910 & \underline{0.9921} & 0.9915 & \textbf{0.9932} \\
Dynamic degree         & 0.6806 & \underline{0.6667} & \textbf{0.6806} & \underline{0.6667} & 0.6528 & \textbf{0.6806} \\
Aesthetic quality      & 0.6287 & \textbf{0.6316} & 0.6266 & 0.6267 & \underline{0.6308} & 0.6211 \\
Imaging quality        & 0.6103 & 0.5936 & \textbf{0.6041} & 0.5819 & \underline{0.5982} & 0.5889 \\
Appearance style       & 0.1949 & 0.1963 & 0.1970 & 0.1969 & \underline{0.1971} & \textbf{0.1980} \\
Human action           & 0.8600 & 0.8300 & \textbf{0.8700} & \underline{0.8600} & \underline{0.8600} & \textbf{0.8700} \\
Temporal style         & 0.2137 & 0.2172 & 0.2127 & 0.2169 & \underline{0.2181} & \textbf{0.2187} \\
Overall consistency    & 0.2247 & 0.2225 & 0.2235 & 0.2231 & \underline{0.2247} & \textbf{0.2260} \\
\midrule
Mean (11 dims)         & 0.6662 & 0.6614 & \textbf{0.6665} & 0.6626 & 0.6635 & \underline{0.6659} \\
\bottomrule
\end{tabular}
\end{table}
\section{VBench Evaluation}
\label{app:vbench}

Table~\ref{tab:vbench} reports eleven of the sixteen VBench
dimensions on HunyuanVideo-13B for both budgets. The five omitted
dimensions (object class, multiple objects, color, spatial
relationship, and scene) are scored by external detectors on their
own dedicated prompt subsets, which are disjoint from the 944-prompt
set used for the fidelity metrics; we therefore do not report them.
Two observations are consistent with the main text. First, these
dimensions are reference-free and nearly saturated: all accelerated
configurations score within $0.03$ of full sampling on every
dimension and within $0.005$ of it in the eleven-dimension mean, and
no schedule is uniformly best. PACE obtains the highest mean at
NFE$=$26 ($0.668$) and the best or second-best value on most
dimensions, but it is marginally lower than SeaCache on aesthetic and
imaging quality at NFE$=$18, and marginally higher on background
consistency and appearance style.
At NFE$=$18, PACE$_{\mathrm{T}}$ has the highest mean
($0.6665$), the two PACE configurations ($0.6665$ and $0.6659$) are
the closest to full sampling ($0.6662$), and PACE exceeds SeaCache
($0.6635$) on nine of the eleven dimensions.
Appendix~\ref{app:gap} gives confidence intervals for the imaging-
and aesthetic-quality gaps to SeaCache and a gap-constrained variant
that narrows them.
These metrics measure generic video quality rather than fidelity to
the full-computation reference, which is why the main text relies on
PSNR, LPIPS, and SSIM for comparison. Second, the dimension most
sensitive to scheduling is \emph{dynamic degree}: uniform and
adaptive schedules \mbox{reduce} motion dynamics relative to full sampling
($0.653$--$0.667$ vs.\ $0.681$), whereas PACE restores the
full-sampling value ($0.681$) at both budgets and with both cache
operators.

\paragraph{Per-prompt robustness.}
The video PSNR margins are consistent at the per-prompt level rather
than driven by outliers: on Wan2.1-1.3B at NFE$=$26, PACE attains
higher PSNR than SeaCache on $98.4\%$ of the 944 VBench prompts, and
a paired bootstrap over prompts ($10^4$ resamples) yields a $95\%$
confidence interval of $[13.1, 14.1]$\,dB for the mean improvement;
the corresponding win rates at NFE$=$18 and on HunyuanVideo-13B all
exceed $95\%$.

\section{Additional Qualitative Results}
\label{app:qualitative}

\begin{figure}[tbp]
\centering
\includegraphics[width=0.8\linewidth]{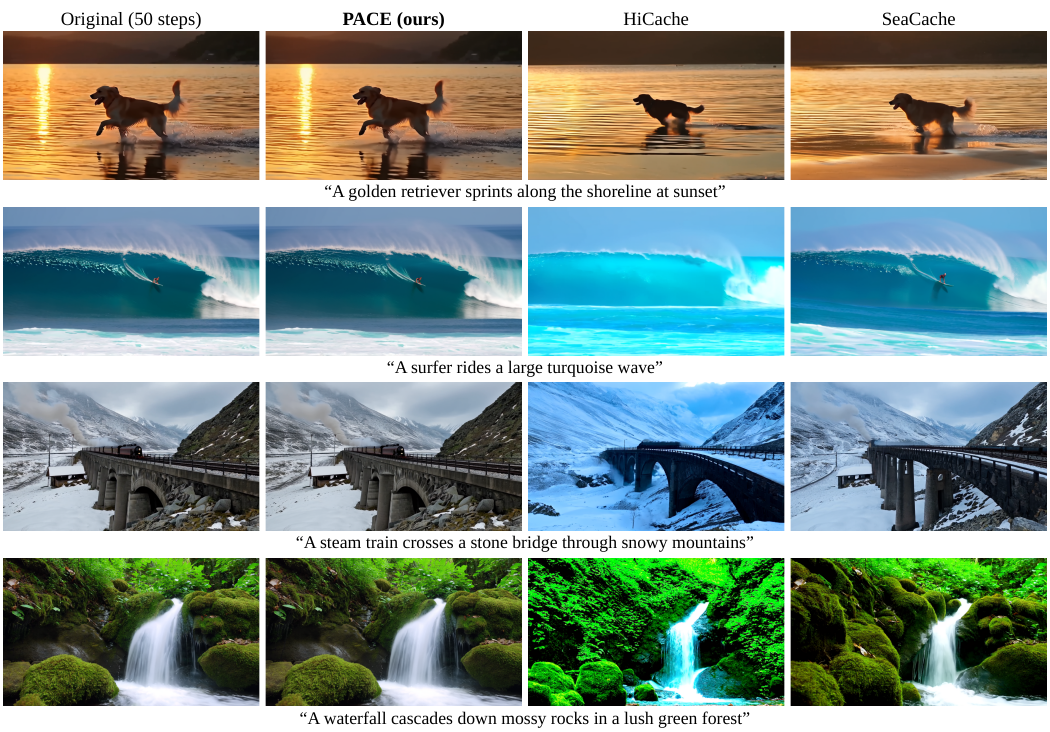}
\caption{Additional qualitative comparison on Wan2.1-1.3B at
NFE$=$26 (middle frame shown). From top to bottom: a running dog, a
surfer, a steam train, and a waterfall.}
\label{fig:appendix_video_qual}
\end{figure}

Figure~\ref{fig:appendix_video_qual} provides additional
motion-centric comparisons on Wan2.1-1.3B at NFE$=$26 beyond the
structure-oriented VBench prompts of the main text. The pattern of
the main-text qualitative figures persists: uniform HiCache and
SeaCache alter scene composition, color balance, or object identity
within a single early cache interval, whereas PACE remains nearly
indistinguishable from the 50-step reference on every prompt.

\section{Spectral-Representation Ablation}
\label{app:rep_ablation}

Table~\ref{tab:rep_ablation} isolates the signal that determines the
schedule. All rows use the HiCache operator at NFE$=$8 with warm-up
anchors $\{0,1,2\}$ on the 199 FLUX.1-dev evaluation prompts, and all
are evaluated against the 50-step reference. The amplitude-only,
phase-only, and PACE rows differ only in the representation $G$ whose
second difference forms the profile, namely $G=|\hat F|$,
$G=\hat F/(|\hat F|+\varepsilon)$ with $\varepsilon=10^{-12}$, and
$G=\hat F$. They share the predicted clean signal $\hat x_1$, the
structure band $\Omega$, the six calibration trajectories, the
normalization, and the equal-mass scheduling. The latent-space variant applies the same curvature
pipeline to the noisy latent $z_t$ instead of $\hat x_1$, and the
early-dense heuristic places all free anchors in the first $30\%$ of
the trajectory.

Early-dense placement falls below the uniform schedule on every
metric, so front-loading alone does not explain the gain of PACE. The
latent-space variant also falls below uniform; on Wan2.1-1.3B, the
profile computed from $z_t$ has a Spearman correlation of about
$-0.99$ with the PACE profile, so the noisy latent would place anchors
in nearly the opposite positions. Phase-only
exceeds amplitude-only by 3.56\,dB PSNR and 0.368 ImageReward, and the
combined proxy of PACE is best on all four metrics, 0.45\,dB above
phase-only. Table~\ref{tab:rep_ablation_backbones} repeats the
amplitude-only comparison on the other three backbones; PACE is
better on every metric.

\begin{table}[tbp]
\caption{Spectral-representation ablation on FLUX.1-dev (HiCache
operator, NFE$=$8, warm-up anchors $\{0,1,2\}$, 199 prompts). $G$ is
the representation whose second difference forms the profile.}
\label{tab:rep_ablation}
\vspace{4pt}
\centering
\small
\begin{tabular}{llcccc}
\toprule
Schedule & $G$ & IR$\uparrow$ & PSNR$\uparrow$ & LPIPS$\downarrow$ & SSIM$\uparrow$ \\
\midrule
Uniform (HiCache)      & ---                             & 0.910 & 15.38 & 0.455 & 0.601 \\
Early-dense heuristic  & ---                             & 0.299 & 12.61 & 0.768 & 0.306 \\
Latent-space curvature & spectrum of $z_t$               & 0.147 & 12.89 & 0.631 & 0.507 \\
Amplitude-only         & $|\hat F|$                      & 0.545 & 14.51 & 0.717 & 0.329 \\
Phase-only             & $\hat F/(|\hat F|+\varepsilon)$ & 0.913 & 18.07 & 0.358 & 0.626 \\
PACE (ours)            & $\hat F$ & \textbf{0.927} & \textbf{18.52} & \textbf{0.342} & \textbf{0.644} \\
\bottomrule
\end{tabular}
\end{table}

\begin{table}[tbp]
\caption{Amplitude-only ablation on the other backbones. PACE rows are
those of Tables~\ref{tab:sit}--\ref{tab:hyv} (SiT-XL/2 at NFE$=$8;
Wan2.1-1.3B and HunyuanVideo-13B at NFE$=$18), and the amplitude-only
rows use the same operator, budget, and evaluation set.}
\label{tab:rep_ablation_backbones}
\vspace{4pt}
\centering
\small
\setlength{\tabcolsep}{3pt}
\begin{tabular}{lccccccccc}
\toprule
 & \multicolumn{3}{c}{SiT-XL/2} & \multicolumn{3}{c}{Wan2.1-1.3B} & \multicolumn{3}{c}{HunyuanVideo-13B} \\
\cmidrule(lr){2-4}\cmidrule(lr){5-7}\cmidrule(lr){8-10}
Schedule & FID$\downarrow$ & sFID$\downarrow$ & IS$\uparrow$ & PSNR$\uparrow$ & LPIPS$\downarrow$ & SSIM$\uparrow$ & PSNR$\uparrow$ & LPIPS$\downarrow$ & SSIM$\uparrow$ \\
\midrule
Amplitude-only & 8.78 & 9.73 & 185.2 & 18.03 & 0.293 & 0.681 & 20.87 & 0.159 & 0.704 \\
PACE (ours) & \textbf{3.94} & \textbf{5.87} & \textbf{228.4} & \textbf{31.78} & \textbf{0.070} & \textbf{0.927} & \textbf{33.20} & \textbf{0.058} & \textbf{0.919} \\
\bottomrule
\end{tabular}
\end{table}

\section{Phase and Amplitude Corruption}
\label{app:corruption}

Table~\ref{tab:corruption} quantifies the phase-swap observation of
Figure~\ref{fig:phase_swap} on FLUX.1-dev (4 prompts,
$512\times512$). At each of 11 probe steps, we corrupt the predicted
clean signal $\hat x_1$ in the latent frequency domain in one of two
ways: \emph{phase corruption} replaces the in-band phase with uniform
random values and keeps the amplitude, and \emph{amplitude
corruption} shuffles the in-band amplitudes and keeps the phase. The
remaining denoising steps run unchanged, and we report the LPIPS of
the final output against the clean reference. At step~0 ($t=1$, pure
noise), both corruptions change the output almost completely. From
step~5 onward, phase corruption yields 3.0--7.0 times the LPIPS of
amplitude corruption, so under these interventions the final output
is several times more sensitive to the in-band phase than to the
in-band amplitude. The
same direction holds on the other backbones: the mean ratio over the
probe steps after step~0 is $3.9\times$ on SiT-XL/2, $4.1\times$ on
Wan2.1-1.3B, and $2.8\times$ on HunyuanVideo-13B.

\begin{table}[tbp]
\caption{Phase versus amplitude corruption of $\hat x_1$ on
FLUX.1-dev (4 prompts, $512\times512$). Entries are the LPIPS of the
final output against the clean reference after the in-band phase or
amplitude is corrupted at step $i$; higher means larger deviation.
$t_c$ is the time at step $i$, with $t=1$ pure noise.}
\label{tab:corruption}
\vspace{4pt}
\centering
\small
\begin{tabular}{rcccc}
\toprule
Step $i$ & $t_c$ & Phase corruption & Amplitude corruption & Ratio \\
\midrule
0  & 1.000 & 1.046 & 1.049 & $1.0\times$ \\
5  & 0.944 & 0.633 & 0.091 & $7.0\times$ \\
10 & 0.883 & 0.138 & 0.040 & $3.5\times$ \\
15 & 0.814 & 0.078 & 0.026 & $3.0\times$ \\
20 & 0.738 & 0.058 & 0.016 & $3.6\times$ \\
25 & 0.653 & 0.039 & 0.009 & $4.3\times$ \\
30 & 0.556 & 0.034 & 0.007 & $4.9\times$ \\
35 & 0.446 & 0.029 & 0.006 & $4.8\times$ \\
40 & 0.320 & 0.024 & 0.004 & $6.0\times$ \\
45 & 0.173 & 0.019 & 0.003 & $6.3\times$ \\
49 & 0.037 & 0.009 & 0.002 & $4.5\times$ \\
\bottomrule
\end{tabular}
\end{table}

\section{Interval-Level Validation of the Proxy}
\label{app:interval}

\paragraph{Schedule-level correlation.}
We sample 24 candidate anchor sets for FLUX.1-dev at NFE$=$8 from a
grid covering uniform, front-loaded, back-loaded, and mixed
strategies. For each set, we compute the bottleneck mass
$\max_j M_j$ (Equation~\eqref{eq:interval_mass}) and the mean
per-step feature extrapolation $\ell_2$ error on six calibration
trajectories, which are disjoint from the 199 evaluation prompts.
Across the 24 sets, the two quantities have a Spearman correlation of
$\rho=0.92$ ($p<0.001$), and the variance of $M_j$ across intervals
correlates with PSNR on the evaluation set at $\rho=-0.76$
($p<0.001$).

\paragraph{Interval-level correlation.}
For each interval $[s,e]$ of the PACE and uniform schedules at
NFE$\in\{8,13,16\}$ (68 intervals in total), we skip the interval by
replaying the predicted residual of step $s$ in place of the denoiser
outputs inside it, keep all other steps at full computation, and
measure the LPIPS between the final output of this run and that of
full 50-step sampling with the same prompt and seed, averaged over 4
prompts. This measures the output sensitivity of an interval under a
replay intervention, not the extrapolation error of a particular
cache operator. The Spearman correlation between $M_j$ and the
interval LPIPS is $\rho=0.72$ ($n=68$). Interval length alone
correlates weakly with LPIPS ($\rho=0.15$), and the partial Spearman
correlation between $M_j$ and LPIPS controlling for length is
$\rho=0.79$, so $M_j$ carries information about interval sensitivity
beyond interval length. The 68 intervals share the same four prompts
and some share endpoints, so we report these correlations as
exploratory descriptive statistics.

\paragraph{Oracle comparison.}
As an oracle, we take the candidate set with the lowest mean per-step
$\ell_2$ error on the six calibration trajectories among the same 24
candidates, i.e., the best schedule in this pool given direct access
to the feature error. PACE comes within 0.31\,dB PSNR of this oracle
without measuring any error online.

\section{NFE Sweep and Matched-Latency Comparison}
\label{app:nfe_sweep}

\begin{figure}[tbp]
\centering
\includegraphics[width=\linewidth]{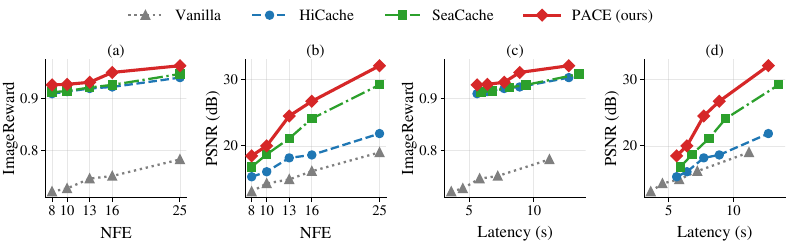}
\caption{NFE sweep on FLUX.1-dev (data of Table~\ref{tab:nfe_sweep}).
(a, b) Quality versus NFE. (c, d) Quality versus wall-clock latency.}
\label{fig:nfe_sweep}
\end{figure}

Table~\ref{tab:nfe_sweep} and Figure~\ref{fig:nfe_sweep} extend the
FLUX.1-dev comparison of Table~\ref{tab:flux} to
NFE$\in\{8,10,13,16,25\}$ on the same 199 prompts at
$1024\times1024$ (50-step reference: ImageReward $0.952$). Vanilla
is step reduction: the standard FLUX.1-dev Euler sampler with its
default shift schedule reduced to $N$ steps, without caching or
feature reuse. Latency follows Section~\ref{sec:experiments} (one
A800 GPU, batch size~1, \texttt{torch.cuda.synchronize}, mean of
eight runs per method); full sampling takes 22.5\,s. The NFE$=$8
column repeats Table~\ref{tab:flux}.

PACE has the best ImageReward, PSNR, and LPIPS at every budget. Its
ImageReward exceeds that of SeaCache by 0.010--0.024 and its PSNR by
1.28--3.37\,dB across all five budgets. PACE and HiCache run the same
number of full computations through the same operator, so their latency
is the same at every budget; SeaCache is slower at every budget
because, in our configuration, it adds a per-step frequency-residual
computation on top of the HiCache operator.

\begin{table}[tbp]
\caption{NFE sweep on FLUX.1-dev (199 prompts, $1024\times1024$).
Vanilla reduces the number of sampling steps without caching.
Latency is in seconds on one A800 GPU; full sampling takes 22.5\,s.}
\label{tab:nfe_sweep}
\vspace{4pt}
\centering
\small
\begin{tabular}{lccccc}
\toprule
NFE & 8 & 10 & 13 & 16 & 25 \\
\midrule
\multicolumn{6}{l}{\emph{ImageReward}$\uparrow$} \\
Vanilla  & 0.721 & 0.727 & 0.746 & 0.751 & 0.783 \\
HiCache  & 0.910 & 0.914 & 0.920 & 0.923 & 0.941 \\
SeaCache & 0.913 & 0.915 & 0.922 & 0.927 & 0.948 \\
PACE (ours) & \textbf{0.927} & \textbf{0.928} & \textbf{0.932} & \textbf{0.951} & \textbf{0.964} \\
\midrule
\multicolumn{6}{l}{\emph{PSNR}$\uparrow$} \\
Vanilla  & 13.16 & 14.37 & 14.98 & 16.21 & 19.03 \\
HiCache  & 15.38 & 16.13 & 18.21 & 18.65 & 21.85 \\
SeaCache & 16.86 & 18.73 & 21.12 & 24.09 & 29.16 \\
PACE (ours) & \textbf{18.52} & \textbf{20.01} & \textbf{24.49} & \textbf{26.69} & \textbf{32.02} \\
\midrule
\multicolumn{6}{l}{\emph{LPIPS}$\downarrow$} \\
Vanilla  & 0.581 & 0.542 & 0.518 & 0.476 & 0.384 \\
HiCache  & 0.455 & 0.384 & 0.341 & 0.297 & 0.191 \\
SeaCache & 0.409 & 0.339 & 0.294 & 0.202 & 0.106 \\
PACE (ours) & \textbf{0.342} & \textbf{0.259} & \textbf{0.151} & \textbf{0.111} & \textbf{0.047} \\
\midrule
\multicolumn{6}{l}{\emph{Latency (s)}$\downarrow$} \\
Vanilla  & 3.6 & 4.5 & 5.8 & 7.2 & 11.2 \\
HiCache  & 5.6 & 6.4 & 7.7 & 8.9 & 12.7 \\
SeaCache & 5.9 & 6.8 & 8.1 & 9.4 & 13.5 \\
PACE (ours) & 5.6 & 6.4 & 7.7 & 8.9 & 12.7 \\
\bottomrule
\end{tabular}
\end{table}

\newpage
\section{Gap-Constrained Variant and Confidence Intervals}
\label{app:gap}

At NFE$=$18 on HunyuanVideo-13B, PACE scores below SeaCache on
imaging quality ($0.5889$ vs.\ $0.5982$) and aesthetic quality
($0.6211$ vs.\ $0.6308$; Table~\ref{tab:vbench}). The mean per-prompt
differences are $0.0093\pm0.0006$ for imaging quality and
$0.0097\pm0.0008$ for aesthetic quality ($95\%$ confidence intervals
over 100 prompts). Both gaps are consistent with the wide
late-trajectory anchor spacing of PACE at this budget. A
gap-constrained variant that caps the gap between consecutive anchors
at $\Delta_{\max}=6$ steps raises imaging quality to $0.5951$ and
aesthetic quality to $0.6289$, narrowing the gaps to SeaCache to
$0.0031$ and $0.0019$, and retains the dynamic-degree advantage over
SeaCache, at a cost of 0.3\,dB PSNR relative to PACE.

\section{Warm-Up Control}
\label{app:warmup}

To isolate the effect of warm-up, Table~\ref{tab:warmup} compares
PACE with Uniform HiCache under both warm-up settings and reports
Uniform TaylorSeer under the same settings. With HiCache, PACE outperforms Uniform HiCache on all four metrics
both with and without warm-up, showing that the warm-up alone does
not account for PACE's advantage.

\begin{table}[!htbp]
\caption{Warm-up control on FLUX.1-dev (NFE$=$8, 199 prompts). Rows
with warm-up use the anchors $\{0,1,2\}$ of Table~\ref{tab:flux}.}
\label{tab:warmup}
\vspace{4pt}
\centering
\small
\begin{tabular}{llcccc}
\toprule
Schedule & Warm-up & IR$\uparrow$ & PSNR$\uparrow$ & LPIPS$\downarrow$ & SSIM$\uparrow$ \\
\midrule
Uniform (TaylorSeer) & $\{0,1,2\}$ & 0.798 & 13.84 & 0.527 & 0.550 \\
Uniform (TaylorSeer) & none        & 0.745 & 13.21 & 0.496 & 0.527 \\
Uniform (HiCache)    & $\{0,1,2\}$ & 0.910 & 15.38 & 0.455 & 0.601 \\
Uniform (HiCache)    & none        & 0.861 & 14.77 & 0.521 & 0.572 \\
PACE (ours)          & $\{0,1,2\}$ & \textbf{0.927} & \textbf{18.52} & \textbf{0.342} & \textbf{0.644} \\
PACE (ours)          & none        & 0.915 & 16.19 & 0.433 & 0.595 \\
\bottomrule
\end{tabular}
\end{table}

\end{document}